\documentclass{article}

\PassOptionsToPackage{numbers, compress}{natbib}
\usepackage[dblblindworkshop, final]{neurips_2026}

\usepackage[utf8]{inputenc}
\usepackage[T1]{fontenc}
\usepackage{microtype}
\usepackage{xcolor}
\usepackage{graphicx}
\usepackage{amsmath,amssymb,amsfonts}
\usepackage{nicefrac}
\usepackage{booktabs}
\usepackage{multirow}
\usepackage{float}
\usepackage{placeins}
\usepackage{subcaption}
\usepackage{algorithm}
\usepackage{algorithmic}
\usepackage{url}
\usepackage{hyperref}

\title{TS-Edit: A Model Editing Framework for Adversarial Defense in Time-Series Foundation Models}
\workshoptitle{TS-LIMITS}

\author{%
  \begin{tabular}{c@{\hspace{4em}}c}
  Vaibhav Achar$^{*}$ &
  Jathin Shettigar Nagabhushan$^{*}$ \\[2pt]
  \textbf{Abhishek Bhardwaj} &
  \textbf{Saptarshi Sengupta}$^{\dagger}$
\end{tabular} \\[10pt]
  Department of Computer Science \\
  San José State University \\[2pt]
  \texttt{\{vaibhav.achar, jathin.shettigarnagabhushan,} \\
  \texttt{abhishek.bhardwaj, saptarshi.sengupta\}@sjsu.edu}
}

\begin{document}

\maketitle

\begingroup
\renewcommand{\thefootnote}{\fnsymbol{footnote}}
\footnotetext[1]{Equal contribution.}
\footnotetext[2]{Corresponding author.}
\endgroup

\begin{abstract}
Time-series foundation models (TSFMs) report strong zero-shot forecasting performance, but where they store factual associations internally that drive a particular forecast, and whether the association can be corrected after a malicious attack are open questions. While these models are increasingly deployed in industrial settings such as power grids, traffic and finance, they remain vulnerable to careful backdoor injections inducing catastrophic operational hazards. To address this, we introduce TS-Edit, a novel model editing framework for adversarial defense in TSFMs. We extend model interpretability approaches built for language models such as causal tracing, ROME, sequential ROME and MEMIT on TimesFM~2.5, a decoder-only transformer model and evaluate the framework on popular time-series benchmarks. We use masked white-box attacks (FGSM, BIM and PGD) to corrupt a single segment of the context window; causal tracing then localizes the damage across various MLP layers and a closed-form rank-one update to the identified feed-forward weight then repairs the corrupted forecast. For instance, a single ROME edit after PGD on UCI Electricity reduces the corrupted-forecast NRMSE by $38.5\times$, with clean-input specificity drift on the order of $10^{-4}$. Reusing the same PGD-localized layer for BIM and FGSM (cross-attack transfer) repairs those attacks by $12.2\times$ and $1.2\times$ respectively, and consistent results across datasets. Subsequent iterative editing exposes a restoration-versus-specificity trade-off. Sequential ROME gives the most consistent restoration across attacks, whereas MEMIT attains both the lowest error and the lowest specificity under the strongest attack, PGD. In every case the clean-input drift remains negligible. Together, these results demonstrate that both the key-value memory interpretation of feed-forward layers and their localized editability can extend beyond language models. The experiments also demonstrate that attack salience within TSFMs can be localized, diagnosed, and repaired through surgical edits to individual weights. Code and experiments are available at \url{https://github.com/sjsu-micosys-lab/ts-edit}.
\end{abstract}

\section{Introduction}

Time-series foundation models extend the ``pretrain once, forecast anywhere''
paradigm to forecasting. TimesFM~\cite{das2024timesfm},
Chronos~\cite{ansari2024chronos}, Moirai~\cite{woo2024moirai}, and recent
mixture-of-expert and long-context variants
\cite{gao2024units,liu2025timerxl,shi2025timemoe} achieve strong zero-shot
performance. However, in domains such as power grids, traffic, and finance,
adversarial or miscalibrated sensor readings can distort an entire forecast
horizon and its downstream decisions.

Time-series robustness has primarily focused on classifiers
\cite{fawaz2019adv_ts,karim2021ts_adv}, leaving foundation-scale forecasters
under FGSM~\cite{goodfellow2015fgsm}, BIM~\cite{kurakin2017bim}, and
PGD~\cite{madry2018pgd} comparatively underexplored. Existing defenses act
globally: adversarial training~\cite{madry2018pgd} retrains the model,
randomized smoothing~\cite{cohen2019smoothing} transforms every input, and
parameter-efficient tuning~\cite{hu2021lora} learns updates through gradient
descent. None identifies where a particular corrupted forecast is mediated
or whether that location can be repaired locally.

We instead adopt the localize-then-edit paradigm from mechanistic
interpretability. Causal tracing~\cite{meng2022rome} identifies
prediction-mediating layers by restoring clean activations in a corrupted
pass. ROME~\cite{meng2022rome} applies rank-one update to a
feed-forward weight, motivated by its key-value memory interpretation
\cite{geva2021kv}, while MEMIT~\cite{meng2023memit} distributes updates
across multiple layers. Extending these methods to numeric contexts requires
redefining the subject, target, and loss for continuous forecasts.

\begin{figure}[t]
  \centering
  \includegraphics[width=\linewidth]
  {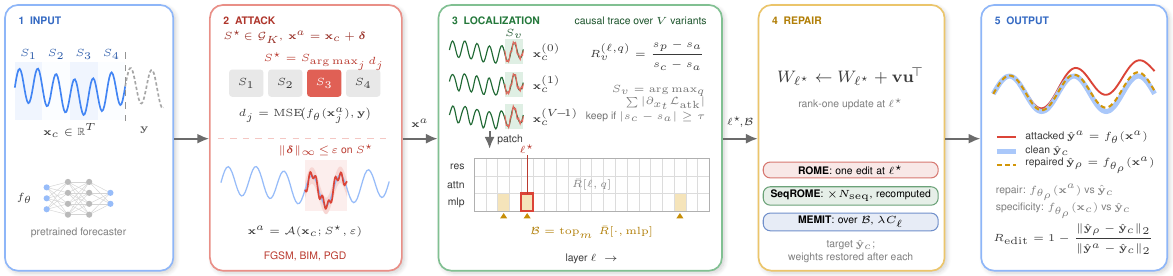}
  \caption{TS-Edit pipeline: segment selection, causal localization, and
  localized model editing.}
  \label{fig:tsedit-overview}
\end{figure}

We introduce TS-Edit, a framework for repairing corrupted forecasts through
localized weight edits. It selects a context segment by its attack-induced
forecast deviation, targets the clean forecast, and uses NRMSE as the editing
loss. Causal tracing localizes the responsible feed-forward layer, which is
edited using ROME, Sequential ROME, or MEMIT. We evaluate FGSM, BIM, and
PGD across UCI Electricity~\cite{trindade2015uci},
ETTh1~\cite{zhou2021informer}, and the LSTNet Traffic
benchmark~\cite{lai2018lstnet}, localizing with PGD and testing if the
identified layer transfers across attacks. Figure~\ref{fig:tsedit-overview} summarizes the TS-Edit pipeline.

Our contributions are:
\begin{itemize}
  \item We formulate adversarial forecast repair as a localize-then-edit
  problem and adapt causal tracing and ROME to TimesFM~2.5 by redefining the
  subject, target, and loss for time series.
  \item We show that attacks on a localized context segment can be traced to
  a narrow set of feed-forward layers and substantially repaired through a
  rank-one update while preserving clean-input behavior across the evaluated
  channels, datasets, and attacks.
  \item We compare single and repeated editing with ROME, Sequential ROME,
  and MEMIT, revealing attack- and dataset-dependent trade-offs between
  forecast restoration and specificity.
\end{itemize}

\subsection{Related work}
\label{app:related-work}

\paragraph{Time-series foundation models.}
Following deep forecasters such as Informer \cite{zhou2021informer}, PatchTST
\cite{nie2023patchtst}, and simple linear baselines \cite{zeng2023dlinear}, a
newer class is pretrained once on large corpora and forecasts unseen domains
zero-shot: TimesFM \cite{das2024timesfm}, Chronos \cite{ansari2024chronos}, Moirai
\cite{woo2024moirai}, and MOMENT \cite{goswami2024moment}, with recent
mixture-of-expert and long-context successors
\cite{shi2025timemoe,liu2025timerxl,gao2024units}
surveyed \citet{liang2024survey}. This line optimizes accuracy and transfer;
how a particular forecast is produced internally, and how it behaves under attack,
is seldom studied. We take that internal computation as the object of repair.

\paragraph{Adversarial attacks and defenses for time series.}
Gradient attacks from image classification, FGSM \cite{goodfellow2015fgsm}, BIM
\cite{kurakin2017bim}, PGD \cite{madry2018pgd}, and C\&W \cite{carlini2017cw},
transfer to sequential inputs, and time-series robustness has centered on
classification \cite{fawaz2019adv_ts,karim2021ts_adv}; attacks on forecasting
\cite{dangnhu2020forecasting} and backdoor threats
\cite{gu2017badnets,jiang2023backdoor} are comparatively rare. The standard
defenses are global, whether adversarial training
\cite{madry2018pgd,zhang2019trades} or input-level smoothing
\cite{cohen2019smoothing}. We instead locate and undo one corruption in place,
leaving the rest of the model as pretrained.

\paragraph{Model editing and interpretability.}
Reading feed-forward layers as key-value memories \cite{geva2021kv} motivated
methods that locate and rewrite specific behaviors: ROME \cite{meng2022rome} and
MEMIT \cite{meng2023memit}, hypernetwork editors such as MEND
\cite{mitchell2022mend}, and recent work on locality and lifelong stability
including WISE \cite{wang2024wise} and null-space constrained AlphaEdit
\cite{fang2025alphaedit}, surveyed by \citet{zhang2024editsurvey}. The
localization step draws on causal mediation \cite{vig2020causal}, activation
patching \cite{zhangnanda2024patching}, transformer circuits
\cite{elhage2021circuits}, and sparse-autoencoder features
\cite{cunningham2023sae,templeton2024scaling}. This literature is almost entirely
about language models and aims to edit knowledge. We repurpose localize-then-edit
for a numeric forecaster and use it as an adversarial defense, redefining the
subject, target, and objective for continuous context windows so the closed-form
update applies unchanged.

\section{Methodology}
\label{sec:method}
\subsection{Model and datasets}
\label{sec:model-data}

We use the 200M-parameter TimesFM~2.5 model~\cite{das2024timesfm}, a
decoder-only transformer with 20 blocks, residual width
$d_{\text{model}}=1280$, and feed-forward dimension
$d_{\text{ff}}\approx5120$. Each feed-forward weight has shape
$(5120,1280)$ and is the target of the rank-one update. TimesFM processes
univariate series in 32-point patches, yielding 32 patches for a 1024-step
context. We evaluate UCI ElectricityLoadDiagrams~\cite{trindade2015uci},
ETTh1~\cite{zhou2021informer}, and Traffic~\cite{lai2018lstnet}, using
\texttt{MT\_253}, \texttt{OT}, and a high-variance Traffic sensor as the
respective focal series. All experiments use a 1024-step context and a
128-step forecast horizon. Preprocessing and channel-selection details are
provided in Appendix~\ref{app:model-data}.We adapt causal tracing and rank-one model editing to diagnose and repair
adversarial corruption in TSFMs. We evaluate three
white-box attacks across UCI Electricity, ETTh1, and Traffic, using
Electricity channel \texttt{MT\_253} as the running example and reporting
additional results in the appendix.

\subsection{Research questions}
\label{sec:rqs}
Our experiments are organized around three research questions.

\noindent\textbf{RQ1:} Do adversarial perturbations change where forecast-relevant information is causally localized inside the model?\\[2pt]
\noindent\textbf{RQ2:} Can a localized model edit recover the clean forecast after an attack, and how do ROME, SeqROME, and MEMIT differ in restoration and specificity?\\[2pt]
\noindent\textbf{RQ3:} Do these localization and repair effects remain consistent across attack families and across UCI Electricity, ETTh1, and Traffic?

These questions separate the mechanistic claim from the repair claim and the question of generalization.

\subsection{Subject selection and experimental protocol}
\label{sec:subject-selection}
Causal tracing requires a subject region whose perturbation changes the
forecast. Unlike language ROME, time-series inputs have no explicit subject
tokens, so we select the subject empirically. We divide the 1024-step context
into four equal segments, apply masked PGD independently to each, and select
the segment producing the largest NRMSE against the clean forecast. This segment is corrupted during subsequent localization and editing.
The next sub-section reports the focal-channel diagnostics.

\subsection{Per-segment attack diagnostic}
\label{sub:segment-diagnostic}

Table~\ref{tab:quarter-subject} reports the forecast error produced by
attacking each of the four context segments independently. The attack has its
largest effect on Q2 according to both MSE and NRMSE against the held-out
future. Figure~\ref{fig:segment_subject} provides the corresponding
forecast-level comparison across the four attacked segments. Together, these
results show that the effect of a localized perturbation varies substantially
with its temporal position and motivates selecting the subject segment
empirically rather than fixing it in advance. Figure~\ref{fig:segment_subject}  in Appendix~\ref{app:segment-diagnostic} gives an extended look of the per-channel diagnostics.

\begin{table}[H]
\caption{Per-segment masked PGD attack on the focal Electricity channel
    \texttt{MT\_253} at the primary absolute perturbation budget
    $\varepsilon=0.2$.}
    \centering
    \small
    \setlength{\tabcolsep}{6pt}
    \begin{tabular}{lcccc}
        \toprule
        Metric & Q0 & Q1 & Q2 & Q3 \\
        \midrule
        MSE vs.\ future
        & $0.0123$
        & $0.3000$
        & $\mathbf{1.7055}$
        & $0.4412$ \\

        NRMSE vs.\ future
        & $0.0926$
        & $0.4577$
        & $\mathbf{1.0913}$
        & $0.5550$ \\
        \bottomrule
    \end{tabular}
    
    \label{tab:quarter-subject}
\end{table}

\subsection{Adversarial corruption}
\label{sec:corruption}

We apply masked white-box FGSM, BIM, and PGD attacks to the selected subject
segment using
\begin{equation}
  \mathbf{x}_{t+1}
  =
  \Pi_{B_\varepsilon(\mathbf{x}_0)}
  \!\left[
    \mathbf{x}_t
    +\alpha\,\mathbf{m}_{S^\star}\odot
    \operatorname{sign}\!\left(
      \nabla_{\mathbf{x}}
      \mathcal{L}_{\mathrm{atk}}(\mathbf{x}_t)
    \right)
  \right],
  \label{eq:pgd-update}
\end{equation}
where
$\mathcal{L}_{\mathrm{atk}}(\mathbf{x})
=\operatorname{MSE}(\hat{\mathbf y}(\mathbf{x}),\mathbf y)$
is measured against the true $H=128$-step future; using the clean forecast
instead would yield a zero gradient at clean initialization. The mask
$\mathbf{m}_{S^\star}$ restricts perturbations to the subject segment, and
$\Pi_{B_\varepsilon(\mathbf{x}_0)}$ enforces the $\ell_\infty$ budget.
Complete attack configurations are provided in
Appendix~\ref{app:attack-config}.

\subsection{Causal localization and model editing}
\label{sec:localize-edit}

Causal tracing caches clean residual, attention, and MLP activations and
patches them into the corrupted pass at each layer $\ell$, site
$q\in\{\mathrm{resid},\mathrm{attn},\mathrm{mlp}\}$, and subject position.
For tracing variant $v$, with subject $S_v$ chosen by largest $\ell_1$
gradient mass (a cheap proxy for $S^\star$), let $s_{\mathrm{clean},v}$,
$s_{\mathrm{adv},v}$, and $s_{\mathrm{patched},v}^{(\ell,q)}$ denote scalar
summaries of the clean, corrupted, and patched forecasts. The causal
restoration fraction is:
\begin{equation}
  R_v^{(\ell,q)}
  =
  \frac{
    s_{\mathrm{patched},v}^{(\ell,q)}
    -s_{\mathrm{adv},v}
  }{
    s_{\mathrm{clean},v}
    -s_{\mathrm{adv},v}
  }.
  \label{eq:restoration}
\end{equation}
Here, $R=1$ denotes full recovery of the clean scalar summary, $R=0$ no
effect, and $R<0$ degradation. Following \citet{meng2022rome}, we retain
variants satisfying
$|s_{\mathrm{clean},v}-s_{\mathrm{adv},v}|\geq\tau$, average their
restoration values into $\bar R[\ell,q]$, and select
$\ell^\star=\arg\max_\ell\bar R[\ell,\mathrm{mlp}]$.

At $\ell^\star$, ROME constructs a normalized key from the mean feed-forward
input $\bar{\mathbf{k}}$ over the corrupted subject positions:
\begin{equation}
  \mathbf{u}
  =
  \frac{
    \bar{\mathbf{k}}
  }{
    \lVert\bar{\mathbf{k}}\rVert_2
  }.
  \label{eq:rome-key}
\end{equation}
It then optimizes a free vector $\boldsymbol{\delta}$ added to the
feed-forward output:
\begin{equation}
  \mathcal{L}_{\mathrm{ROME}}(\boldsymbol{\delta})
  =
  \operatorname{MSE}
  \!\left(
    \hat{\mathbf{y}}(\boldsymbol{\delta}),
    \hat{\mathbf{y}}_c
  \right)
  +
  \beta
  \frac{
    \lVert\boldsymbol{\delta}\rVert_2^2
  }{
    \lVert\mathbf{z}_0\rVert_2^2
  }.
  \label{eq:rome-objective}
\end{equation}
We minimize Equation~\eqref{eq:rome-objective} for 30 Adam steps with
learning rate $0.5$ and a norm clamp, then compute
$\mathbf{v}=\boldsymbol{\delta}/(\bar{\mathbf{k}}^\top\mathbf{u})$.
The resulting rank-one update is:
\begin{equation}
  W_{\ell^\star}
  \leftarrow
  W_{\ell^\star}
  +
  \mathbf{v}\mathbf{u}^{\top}.
  \label{eq:rome-update}
\end{equation}

\subsection{Repeated editing and evaluation}
\label{sec:repeated-editing}

\emph{Sequential ROME} applies eight rank-one edits at the same layer
$\ell^\ast$, recomputing $\mathbf u$ and $\mathbf v$ after each edit.
\emph{Iterative MEMIT}~\cite{meng2023memit} distributes the correction over
the top-$m$ MLP-restoration layers $\mathcal B$ using
\begin{equation}
\Delta W_{r,\ell}
=
R_{r,\ell} K_{r,\ell}^{\top}
\left(
  \lambda C_{0,\ell}
  +
  K_{r,\ell}K_{r,\ell}^{\top}
\right)^{-1},
\quad \text{for } \ell\in\mathcal{B}.
\label{eq:memit}
\end{equation}
Here, $C_{0,\ell}$ is the preserve covariance, $\lambda$ its regularization
strength, $K_{r,\ell}$ the editing keys, and $R_{r,\ell}$ the residual
changes assigned to layer $\ell$. We evaluate MEMIT after one and five
iterations. Causal restoration in Equation~\eqref{eq:restoration} is used only for
localization. We evaluate forecast repair using the NRMSE-based
edit-restoration fraction
\begin{equation}
R_{\mathrm{edit}}
=
1-
\frac{
  \operatorname{NRMSE}
  \left(
    \hat{\mathbf y}_{\mathrm{edit}},
    \hat{\mathbf y}_{c}
  \right)
}{
  \operatorname{NRMSE}
  \left(
    \hat{\mathbf y}_{\mathrm{adv}},
    \hat{\mathbf y}_{c}
  \right)
}.
\label{eq:edit-restoration}
\end{equation}
Thus, $R_{\mathrm{edit}}=1$ denotes complete recovery, $R_{\mathrm{edit}}=0$
no improvement, and $R_{\mathrm{edit}}<0$ degradation. We report
$R_{\mathrm{edit}}$, NRMSE against clean forecast, and specificity
between clean-input predictions from edited and unedited models.

\subsection{Algorithmic Summary}
Algorithm~\ref{alg:ts-edit} summarizes the complete TS-Edit pipeline, from
empirical subject selection and causal localization to adversarial corruption
and model editing.

\begin{algorithm}[H]
\small
\caption{Causal Localization and Adversarial Forecast Repair}
\label{alg:ts-edit}
\textbf{Input}: Forecaster $f_\theta$, clean context $\mathbf{x}_c$,
held-out future $\mathbf y$, segments $\mathcal G_K$, tracing variants
$\mathcal V$, layers $\mathcal L$, sites
$\mathcal Q=\{\mathrm{resid},\mathrm{attn},\mathrm{mlp}\}$,
attack $a$, editor $\rho$, iterations $N_\rho$, MEMIT width $m$ with
preserve contexts $\mathcal X_{\rm pre}$, threshold $\tau$\\
\textbf{Output}: Subject $S^\star$, restoration profile $\bar R$,
localized layer $\ell^\star$, edited parameters $\theta_\rho$
\begin{algorithmic}[1]
\STATE $\hat{\mathbf y}_c\gets f_\theta(\mathbf{x}_c)$; attack each
$S_j\in\mathcal G_K$ with masked PGD against $\mathbf y$ and score
$d_j\gets\operatorname{MSE}(f_\theta(\mathbf{x}^a_j),\mathbf y)$
\STATE $S^\star\gets S_{\arg\max_j d_j}$
\STATE Generate $\mathbf{x}^a$ on $S^\star$ using
$a\in\{\mathrm{PGD},\mathrm{FGSM},\mathrm{BIM}\}$
\FORALL{$v\in\mathcal V$}
  \STATE Form $\mathbf{x}_c^{(v)}$ ($\mathbf{x}_c$ for $v=0$, a noised copy
  otherwise), select $S_v$ by absolute MSE-gradient mass, attack $S_v$ with
  masked PGD, and record the scalar summaries $s_{c,v},s_{a,v}$
  \STATE Keep $v$ only if $|s_{c,v}-s_{a,v}|\ge\tau$; then cache the clean
  activations and patch each $(\ell,q)\in\mathcal L\times\mathcal Q$ over
  $S_v$ to obtain $R_v^{(\ell,q)}$
\ENDFOR
\STATE $\bar R[\ell,q]\gets\operatorname{mean}_{v:\,\mathrm{effective}}
R_v^{(\ell,q)}$; $\ell^\star\gets\arg\max_\ell\bar R[\ell,\mathrm{mlp}]$
\IF{$\rho\in\{\mathrm{ROME},\mathrm{SeqROME}\}$}
  \FOR[$N_\rho=1$ for ROME]{$r=1,\ldots,N_\rho$}
    \STATE Recompute $(\mathbf u_r,\mathbf v_r)$ under the current
    weights and apply $W_{\ell^\star}\gets W_{\ell^\star}
    +\mathbf v_r\mathbf u_r^\top$
  \ENDFOR
\ELSE
  \STATE Select the top-$m$ layers $\mathcal B$ by $\bar R[\ell,\mathrm{mlp}]$
  and estimate the fixed preserve covariances $\{C_\ell\}_{\ell\in\mathcal B}$
  \FOR{$r=1,\ldots,N_\rho$}
    \STATE Optimize the deepest-layer target $\mathbf z_r^\star$ and
    spread residual MEMIT updates across $\mathcal B$
  \ENDFOR
\ENDIF
\STATE \textbf{return} $S^\star,\bar R,\ell^\star,\theta_\rho$
\end{algorithmic}
\end{algorithm}

\section{Results}
\label{sec:results}

We present the results by research question rather than by dataset. UCI Electricity
\texttt{MT\_253} remains the running example. ETTh1 and Traffic are then used as independent checks of the same
procedure. For each research question, the main text shows the representative mechanism and the compact
cross-dataset evidence needed to support the claim. The complete per-dataset breakdown is retained in
the appendix and in Table~\ref{tab:seed-sweep-all}. 

We organize our evaluation around three research questions (RQs) and compare
the corrupted forecast, single-shot ROME at the traced layer, iterated MEMIT
over the top-three MLP-restoration layers, and Sequential ROME (SeqROME).
We use Electricity channel \texttt{MT\_253} under PGD as the running example,
then repeat the comparison across FGSM, BIM, and PGD on ETTh1 and Traffic.
Each attack uses 10 seeds at $\varepsilon=0.2$. Results are reported as
mean\,$\pm$\,standard deviation unless otherwise noted.

\subsection{RQ 1: Are causal localization patterns robust to adversaries?}
\label{sec:rq1}

\paragraph{Attack and segment selection.}The attack drives the horizon away from
the clean forecast, with pre-repair NRMSE$_{\text{adv}}=0.889\pm0.078$ and
MAE$_{\text{adv}}=0.909\pm0.075$ over 10 seeds (Table~\ref{tab:seed-sweep-all}),
while the clean context outside Q2 is unchanged. Figure~\ref{fig:segment_subject}
 (Appendix~\ref{app:segment-diagnostic}) confirms that of the four segments, only the gradient-selected one produces a
large forecast shift when actually corrupted, supporting the segment-scoring
rule from Section ~\ref{sec:method}.

\begin{figure}[H]
  \centering
  \includegraphics[width=0.7\linewidth]{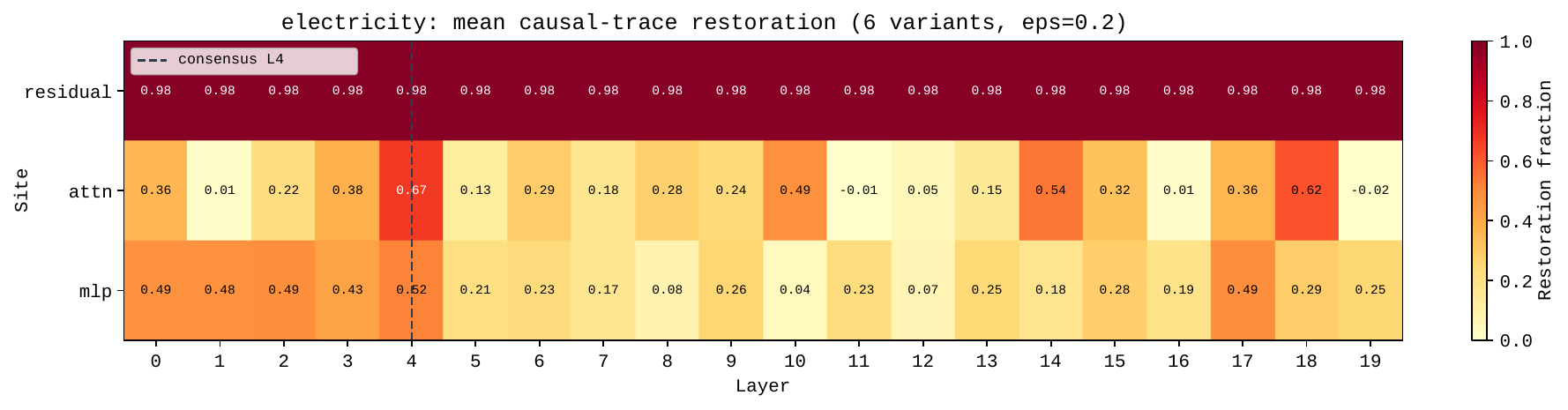}
  \caption{Layer-wise causal-trace restoration at $\varepsilon=0.2$.}
  \label{fig:trace}
\end{figure}

\paragraph{Causal tracing.}
Figure~\ref{fig:trace} plots the restoration curve across all 20 blocks for
the residual, attention, and MLP sites at the subject segment Q2, averaged
over six clean-context noise variants. Restoration is maximized at the MLP
site of block~4 (consensus across variants); this becomes the ROME target
layer, and $\{2,4,17\}$ becomes the MEMIT band (top-3 MLP-restoration).

\subsection{RQ 2: Can localized model edits recover the clean forecast?}
\label{sec:rq2}

\begin{figure}[!htbp]
  \centering
  \includegraphics[width=\linewidth]
  {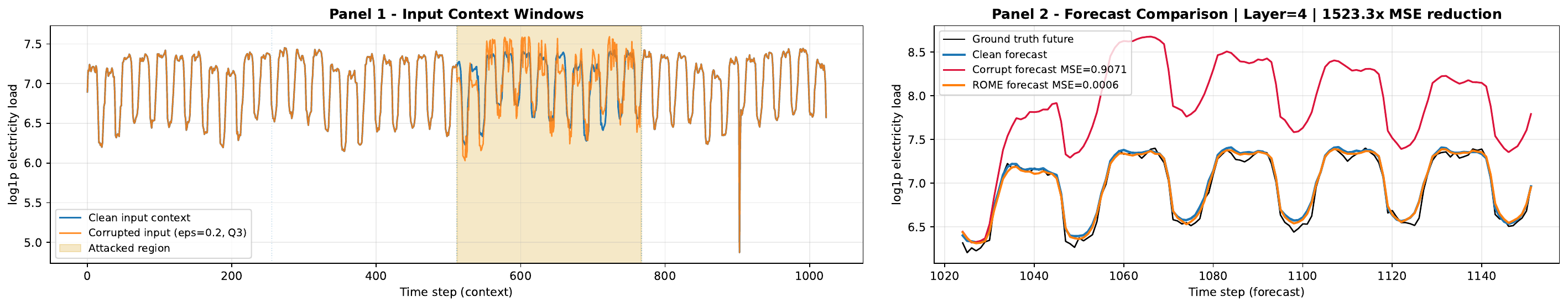}
  \caption{ROME repair at $\varepsilon=0.2$. Left: clean and adversarial
  input contexts, with the attacked segment highlighted. Right: the
  adversarial forecast and the ROME-corrected forecast at the L4.}
  \label{fig:rome-repair}
\end{figure}

\paragraph{ROME repair under PGD
(\(\boldsymbol{\varepsilon}=\mathbf{0.2}\)).}
A single ROME edit at L4 recovers most of the clean trajectory. It reduces
NRMSE$_{\text{vs clean}}$ from $0.889\pm0.078$ before repair to
$0.0231\pm0.0013$ after repair. Similar improvements are observed in MAE
and WQL, as summarized in Table~\ref{tab:seed-sweep-all}. The edited
model's prediction on the \emph{clean} input remains visually close to
that of the unedited model, indicating that the edit introduces little
drift on the clean context (Figure~\ref{fig:rome-repair}).

\begin{table}[t]
  \caption{Full cross-dataset and cross-attack editing results at the fixed
  absolute perturbation $\varepsilon=0.2$.}
  \centering
  \scriptsize
  \setlength{\tabcolsep}{2.5pt}
  \renewcommand{\arraystretch}{0.82}
  \begin{tabular}{lll lll}
    \toprule
    Dataset & Method & Metric & PGD & FGSM & BIM \\
    \midrule

    \multirow{18}{*}{Electricity}
    & Attacked & NRMSE & $0.8886 \pm 0.0780$ & $0.0189$ & $0.3367$ \\
    & & MAE   & $0.9096 \pm 0.0753$ & $0.0174$ & $0.3456$ \\
    & & WQL   & $0.3764 \pm 0.0301$ & $0.0143$ & $0.1466$ \\
    \cmidrule(lr){2-6}

    & ROME     & NRMSE & $0.0231 \pm 0.0013$ & $0.0158$ & $0.0275$ \\
    & & MAE   & $0.0205 \pm 0.0011$ & $0.0141$ & $0.0259$ \\
    & & WQL   & $0.0132 \pm 0.0004$ & $0.0137$ & $0.0144$ \\
    & & $\mathbf{R}_{\mathrm{edit}}$
      & $0.9738 \pm 0.0030$ & $0.1631$ & $0.9183$ \\
    & & Spec
      & $(2.57 \pm 0.88)\!\times\!10^{-4}$
      & $2.51\!\times\!10^{-6}$
      & $1.26\!\times\!10^{-4}$ \\
    \cmidrule(lr){2-6}

    & SeqROME  & NRMSE & $0.0168 \pm 0.0023$ & $0.0135$ & $0.0147$ \\
    & & MAE   & $0.0145 \pm 0.0022$ & $0.0119$ & $0.0134$ \\
    & & WQL   & $0.0130 \pm 0.0005$ & $0.0134$ & $0.0127$ \\
    & & $\mathbf{R}_{\mathrm{edit}}$
      & $0.9809 \pm 0.0033$ & $0.2855$ & $0.9563$ \\
    & & Spec
      & $(1.74 \pm 0.53)\!\times\!10^{-4}$
      & $2.02\!\times\!10^{-5}$
      & $1.37\!\times\!10^{-4}$ \\
    \cmidrule(lr){2-6}

    & MEMIT    & NRMSE & $0.0145 \pm 0.0020$ & $0.0144$ & $0.0174$ \\
    & & MAE   & $0.0121 \pm 0.0018$ & $0.0131$ & $0.0147$ \\
    & & WQL   & $0.0121 \pm 0.0007$ & $0.0137$ & $0.0133$ \\
    & & $\mathbf{R}_{\mathrm{edit}}$
      & $0.9834 \pm 0.0037$ & $0.2355$ & $0.9485$ \\
    & & Spec
      & $(5.25 \pm 1.93)\!\times\!10^{-5}$
      & $9.78\!\times\!10^{-7}$
      & $1.55\!\times\!10^{-4}$ \\

    \midrule

    \multirow{18}{*}{ETTh1}
    & Attacked & NRMSE & $0.0824 \pm 0.0004$ & $0.0698$ & $0.0781$ \\
    & & MAE   & $0.3901 \pm 0.0023$ & $0.3286$ & $0.3689$ \\
    & & WQL   & $0.3615 \pm 0.0006$ & $0.3589$ & $0.3591$ \\
    \cmidrule(lr){2-6}

    & ROME     & NRMSE & $0.0300 \pm 0.0005$ & $0.0199$ & $0.0270$ \\
    & & MAE   & $0.1393 \pm 0.0030$ & $0.0820$ & $0.1225$ \\
    & & WQL   & $0.3336 \pm 0.0005$ & $0.3308$ & $0.3310$ \\
    & & $\mathbf{R}_{\mathrm{edit}}$
      & $0.6356 \pm 0.0057$ & $0.7147$ & $0.6550$ \\
    & & Spec
      & $0.0326 \pm 0.0009$
      & $0.0415$
      & $0.0339$ \\
    \cmidrule(lr){2-6}

    & SeqROME  & NRMSE & $0.0242 \pm 0.0011$ & $0.0241$ & $0.0290$ \\
    & & MAE   & $0.0975 \pm 0.0055$ & $0.0976$ & $0.1173$ \\
    & & WQL   & $0.2930 \pm 0.0034$ & $0.2927$ & $0.2878$ \\
    & & $\mathbf{R}_{\mathrm{edit}}$
      & $0.7069 \pm 0.0133$ & $0.6549$ & $0.6292$ \\
    & & Spec
      & $0.0259 \pm 0.0011$
      & $0.0265$
      & $0.0240$ \\
    \cmidrule(lr){2-6}

    & MEMIT    & NRMSE & $0.0643 \pm 0.0005$ & $0.0604$ & $0.0625$ \\
    & & MAE   & $0.3041 \pm 0.0022$ & $0.2841$ & $0.2953$ \\
    & & WQL   & $0.3406 \pm 0.0011$ & $0.3429$ & $0.3387$ \\
    & & $\mathbf{R}_{\mathrm{edit}}$
      & $0.2201 \pm 0.0065$ & $0.1348$ & $0.2002$ \\
    & & Spec
      & $(1.15 \pm 0.08)\!\times\!10^{-3}$
      & $2.07\!\times\!10^{-3}$
      & $1.25\!\times\!10^{-3}$ \\

    \midrule

    \multirow{18}{*}{Traffic}
    & Attacked & NRMSE & $0.8352 \pm 0.5238$ & $0.1302$ & $0.2924$ \\
    & & MAE   & $0.2938 \pm 0.2010$ & $0.0348$ & $0.0930$ \\
    & & WQL   & $0.1124 \pm 0.0700$ & $0.0183$ & $0.0320$ \\
    \cmidrule(lr){2-6}

    & ROME     & NRMSE & $0.2254 \pm 0.0634$ & $0.1135$ & $0.1580$ \\
    & & MAE   & $0.0791 \pm 0.0270$ & $0.0303$ & $0.0440$ \\
    & & WQL   & $0.0285 \pm 0.0084$ & $0.0176$ & $0.0164$ \\
    & & $\mathbf{R}_{\mathrm{edit}}$
      & $0.6392 \pm 0.1877$ & $0.1283$ & $0.4594$ \\
    & & Spec
      & $(8.66 \pm 9.25)\!\times\!10^{-5}$
      & $7.25\!\times\!10^{-6}$
      & $7.82\!\times\!10^{-5}$ \\
    \cmidrule(lr){2-6}

    & SeqROME  & NRMSE & $0.1110 \pm 0.0568$ & $0.0804$ & $0.0555$ \\
    & & MAE   & $0.0385 \pm 0.0223$ & $0.0219$ & $0.0165$ \\
    & & WQL   & $0.0186 \pm 0.0055$ & $0.0158$ & $0.0125$ \\
    & & $\mathbf{R}_{\mathrm{edit}}$
      & $0.8525 \pm 0.0358$ & $0.3828$ & $0.8101$ \\
    & & Spec
      & $(1.19 \pm 0.67)\!\times\!10^{-4}$
      & $5.81\!\times\!10^{-5}$
      & $1.51\!\times\!10^{-4}$ \\
    \cmidrule(lr){2-6}

    & MEMIT    & NRMSE & $0.1085 \pm 0.0688$ & $0.0723$ & $0.0620$ \\
    & & MAE   & $0.0388 \pm 0.0272$ & $0.0198$ & $0.0181$ \\
    & & WQL   & $0.0184 \pm 0.0065$ & $0.0150$ & $0.0128$ \\
    & & $\mathbf{R}_{\mathrm{edit}}$
      & $0.8702 \pm 0.0154$ & $0.4448$ & $0.7879$ \\
    & & Spec
      & $(4.02 \pm 2.11)\!\times\!10^{-5}$
      & $8.39\!\times\!10^{-6}$
      & $3.89\!\times\!10^{-5}$ \\

    \bottomrule
  \end{tabular}
\vspace{4pt}

  \label{tab:seed-sweep-all}
\end{table}

Table~\ref{tab:seed-sweep-all} presents the complete evaluation across Electricity, ETTh1, and Traffic under
PGD, FGSM, and BIM, including restoration and specificity.

\paragraph{Iterative editors: SeqROME vs.\ MEMIT.}
Under PGD, both iterative editors improve upon single-shot ROME.
SeqROME reduces NRMSE from $0.889\pm0.078$ to
$0.0168\pm0.0023$, while MEMIT achieves the lowest NRMSE of
$0.0145\pm0.0020$. MEMIT also obtains the lowest MAE
($0.0121\pm0.0018$) and WQL ($0.0121\pm0.0007$), with a mean
$R_{\mathrm{edit}}$ of 0.9834, making it the strongest of
the three editors under PGD. Additional convergence curves and
forecast-level comparisons are provided in
Appendix~\ref{app:rq2-electricity}.


\subsection{RQ 3: Do these effects remain consistent across attacks and datasets?}
\label{sec:generalization}

We test if the Electricity findings remain consistent across attacks, strengths, and datasets.

\paragraph{Cross-attack comparison.}
Using the PGD-localized layer without re-tracing, we apply ROME under PGD,
BIM, and FGSM at $\varepsilon=0.2$. On Electricity, ROME reduces mean NRMSE
from 0.889 to 0.023 under PGD, from $0.337$ to
$0.028$ under BIM, and from $0.019$ to $0.016$ under FGSM, with mean
specificity at most $2.57\times10^{-4}$. PGD produces the largest shift,
whereas FGSM is nearly inert at this budget. Complete results for all
datasets, attacks, and editors are reported in
Table~\ref{tab:seed-sweep-all}.

\paragraph{Budget sweep.}
Appendix Tables~\ref{tab:eps-sweep}-\ref{tab:eps-traffic} evaluate
single-seed ROME repair for
$\varepsilon\in\{0.1,0.2,0.3,0.4\}$. PGD and BIM generally become more
damaging as the budget increases, whereas FGSM remains comparatively weak.
ROME maintains low post-repair error across the evaluated budgets.
Appendix~\ref{app:eps-radar} visualizes these results.

\paragraph{Cross-dataset comparison.}
Across Electricity, ETTh1, and Traffic, ROME consistently reduces
attack-induced forecast error, while SeqROME and MEMIT often reduce the
remaining error further. Neither of the iterative editor dominates every
dataset and attack combination: their NRMSE and specificity advantages vary
with the dataset and attack. Thus, localized editing transfers across the
evaluated settings, but the preferred editor remains setting-dependent
(Table~\ref{tab:seed-sweep-all}).

\section{Conclusion}

We studied adversarial robustness in TimesFM~2.5 as a localize-and-repair problem rather than only as a
forecasting error problem. Across UCI Electricity, ETTh1, and Traffic, and under FGSM, BIM, and PGD, the
experiments address three questions. First, causal tracing can identify a small set of feed-forward layers
whose clean activations restore an attacked forecast. Second, editing at the localized site can recover much
of the clean forecast, with SeqROME giving the most consistent residual error reduction across attack
families, while MEMIT attains the lowest error under PGD on Electricity and Traffic datasets.
Third, the repair effect persists across datasets and attack families, although specificity is more sensitive
to the dataset and editing method. The ETTh1 results make this distinction especially clear for MEMIT.
Together, these findings suggest that causal localization and model editing provide a useful way to study
how adversarial perturbations propagate through time-series foundation models, while also showing that
successful restoration and local, non-disruptive editing should be evaluated separately.


\clearpage
\bibliographystyle{plainnat}
\bibliography{references}

\clearpage

\clearpage
\clearpage
\appendix

\raggedbottom

\captionsetup[table]{skip=6pt}

\setcounter{topnumber}{3}
\setcounter{totalnumber}{4}
\renewcommand{\topfraction}{0.95}
\renewcommand{\textfraction}{0.05}

\makeatletter
\setlength{\@fptop}{0pt}
\setlength{\@fpsep}{10pt}
\setlength{\@fpbot}{0pt plus 1fil}
\makeatother

\section{Additional background and method details}
\label{app:background-method}

\subsection{Attack configuration}
\label{app:attack-config}

All attacks are restricted to the empirically selected subject segment using
a binary mask; values outside this segment remain unchanged. FGSM performs
one deterministic full-budget update with $T=1$ and
$\alpha=\varepsilon$. BIM starts from the clean input and performs $T=10$
updates with $\alpha=\varepsilon/8$. PGD performs $T=50$ updates with
$\alpha=\varepsilon/20$ and uses five restarts initialized with masked
uniform noise from $[-\varepsilon,\varepsilon]$. We retain the restart with
the highest final attack loss.

The perturbation budget $\varepsilon$ is a literal $\ell_\infty$ radius in
the preprocessed input space and is not rescaled by the context standard
deviation. For Electricity, the attack is applied after the $\log(1+x)$
transformation; TimesFM performs its normalization internally. Gradients are
computed through the differentiable decoder, while reported predictions use
the configured TimesFM forecasting path.

The primary experiments use $\varepsilon=0.2$ and repeat the complete
localization-and-editing pipeline over 10 seeds for each attack. PGD varies
across seeds because of its random initialization and restart selection.
FGSM and BIM are deterministic for a fixed window, so their across-seed
variation arises from subsequent localization and editing stages rather than
from attack generation.

\begin{figure}[H]
  \centering
  \includegraphics[width=0.7\linewidth]{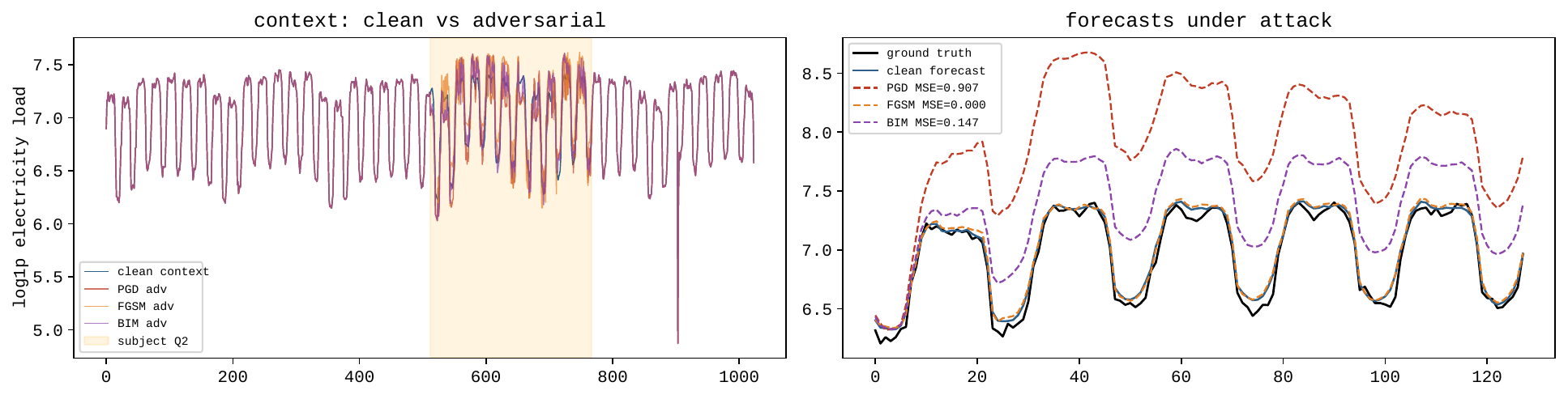}
  \caption{Left: Clean and adversarial contexts. Right:
  Resulting attacked forecast w.r.t clean forecast.}
  \label{fig:attack}
\end{figure}

\subsection{Extended per-segment attack diagnostic}
\label{app:segment-diagnostic}

\begin{figure}[H]
  \centering
  \includegraphics[width=0.83\linewidth]
  {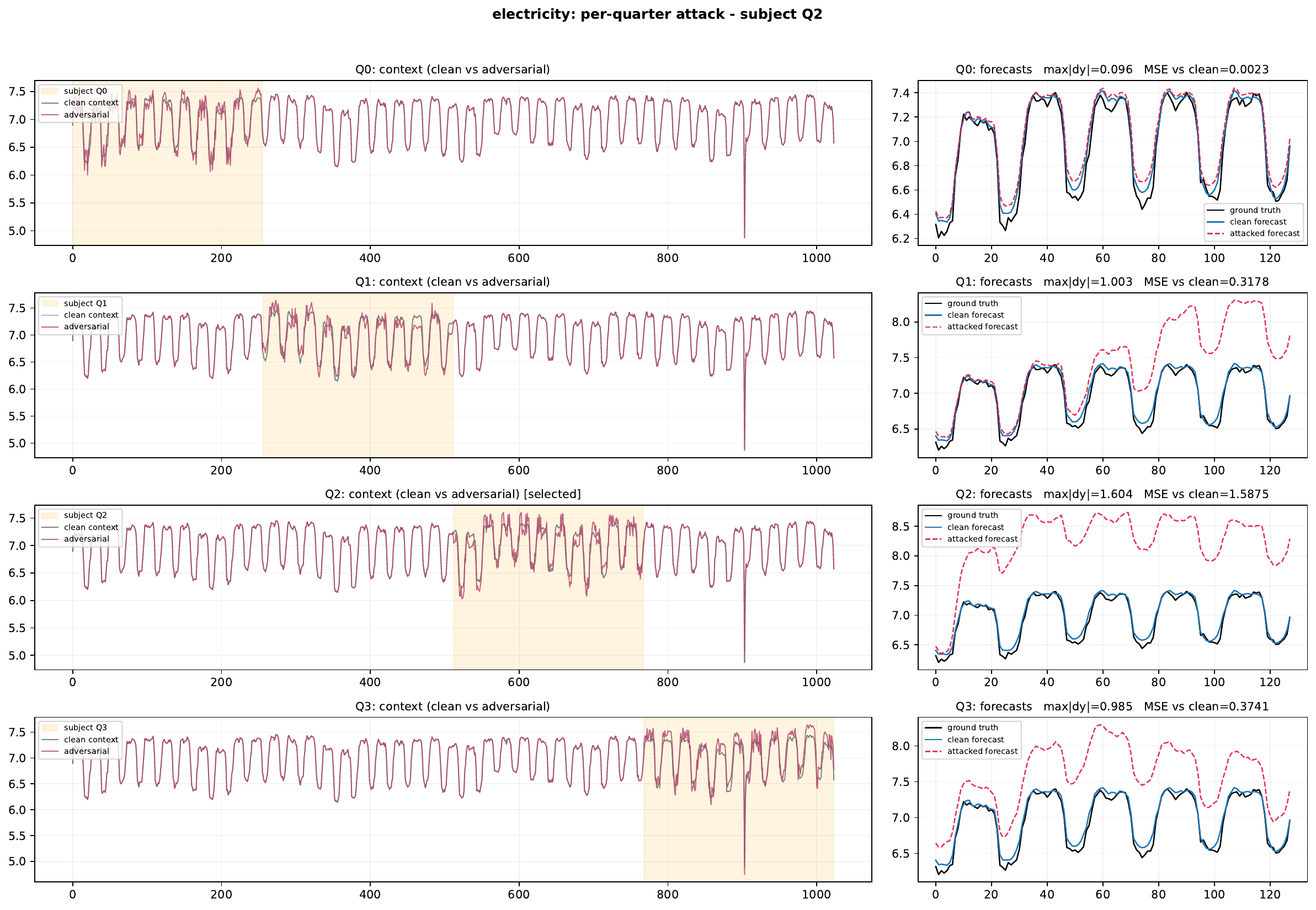}
  \caption{Per-segment attack diagnostic on the focal Electricity channel.
  Each panel runs the same attack on a different segment of the 1024-step
  context. The resulting forecast deviations show that attack sensitivity
  varies substantially with temporal position.}
  \label{fig:segment_subject}
\end{figure}

\FloatBarrier

\subsection{Model and dataset details}
\label{app:model-data}

TimesFM~2.5~\cite{das2024timesfm} processes each univariate series
independently in non-overlapping 32-point patches. Thus, each 1024-step
context produces 32 input patches, followed by a 128-step forecast horizon.

UCI ElectricityLoadDiagrams~\cite{trindade2015uci} contains 15-minute load
measurements from 370 clients. We aggregate the measurements hourly, apply
a $\log(1+x)$ transformation before the model's internal RevIN
normalization~\cite{kim2022revin}, and filter channels using mean load,
coefficient of variation, and median proximity. Seven channels are sampled
evenly from the retained set, with \texttt{MT\_253} used as the focal
series.

For ETTh1~\cite{zhou2021informer}, we use the oil-temperature variable
\texttt{OT} as the focal series without additional filtering or
transformation. For Traffic~\cite{lai2018lstnet}, we rank sensors by
variance and select the highest-variance sensor whose initial 1024-step
window has non-trivial variability and no missing values. Occupancy rates
are clipped to $[0,1]$.

\section{Additional results for RQ1: causal tracing}
\label{app:rq1}

\begin{figure}[H]
  \centering
  \includegraphics[width=\linewidth]
  {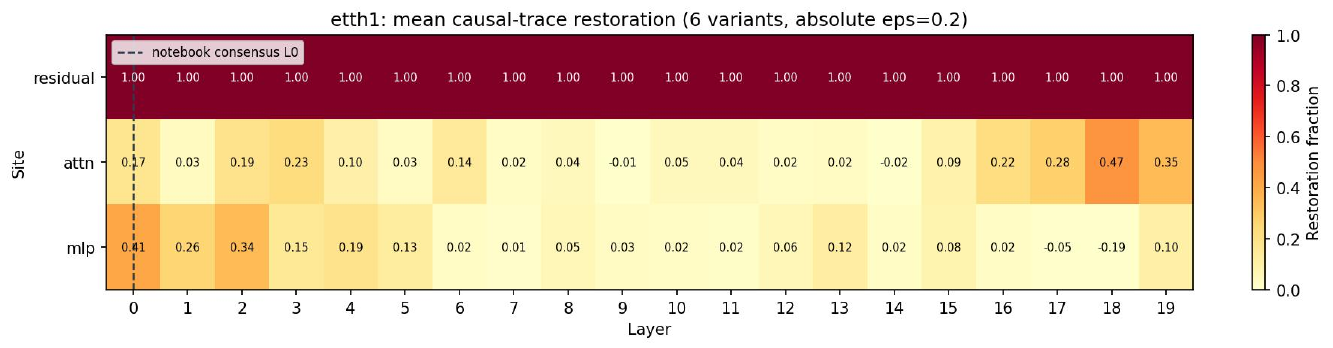}
  \caption{Layer-wise causal-trace restoration on ETTh1 (\texttt{OT}) at
  $\varepsilon=0.2$, averaged over six tracing variants, for the residual,
  attention, and MLP sites across all 20 blocks. The MLP profile peaks at
  block~0, which is selected as the ROME editing layer.}
  \label{fig:trace-etth1}
\end{figure}

\begin{figure}[H]
  \centering
  \includegraphics[width=\linewidth]
  {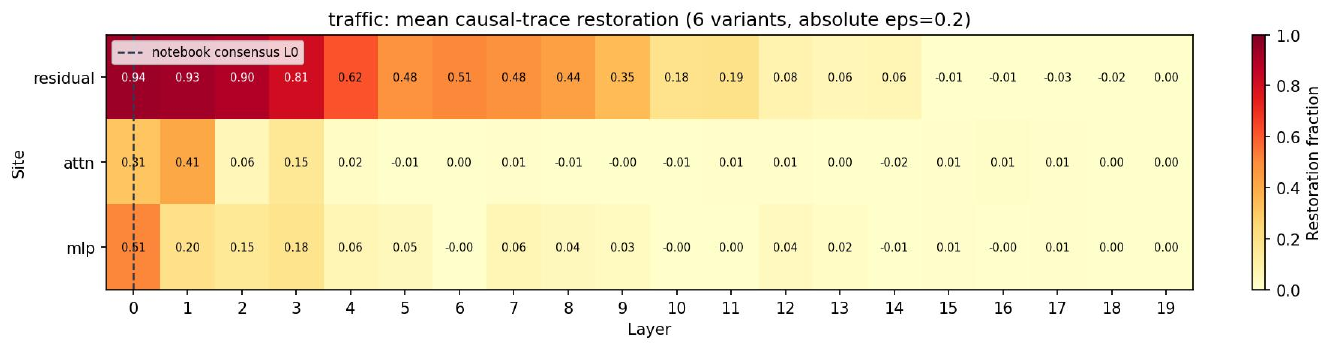}
  \caption{Layer-wise causal-trace restoration on Traffic
  (highest-variance sensor) at $\varepsilon=0.2$, in the same format as
  Figure~\ref{fig:trace-etth1}. The MLP restoration again concentrates in
  the earliest blocks and peaks at block~0.}
  \label{fig:trace-traffic}
\end{figure}

The main text localizes the corruption on the Electricity running example
(Figure~\ref{fig:trace}). Figures~\ref{fig:trace-etth1} and
\ref{fig:trace-traffic} repeat the causal-trace diagnostic on ETTh1 and
Traffic, averaging restoration over the six clean-context tracing variants
for the residual, attention, and MLP sites at each of the 20 transformer
blocks. On both datasets, the MLP restoration profile concentrates in the
earliest blocks and peaks at block~0, which is selected as the editing layer.
Attention contributes little, while the residual stream is restored in the
early layers because patching it copies the clean state wholesale. The peak
layer differs from the Electricity example, confirming that the editing site
is dataset-specific, but the qualitative localization pattern remains stable.

\FloatBarrier

\section{Additional results for RQ2: model editing}
\label{app:rq2}

\subsection{Electricity editor convergence and attack-wise repair}
\label{app:rq2-electricity}

\begin{figure}[t]
  \centering
  \includegraphics[width=0.8\linewidth]{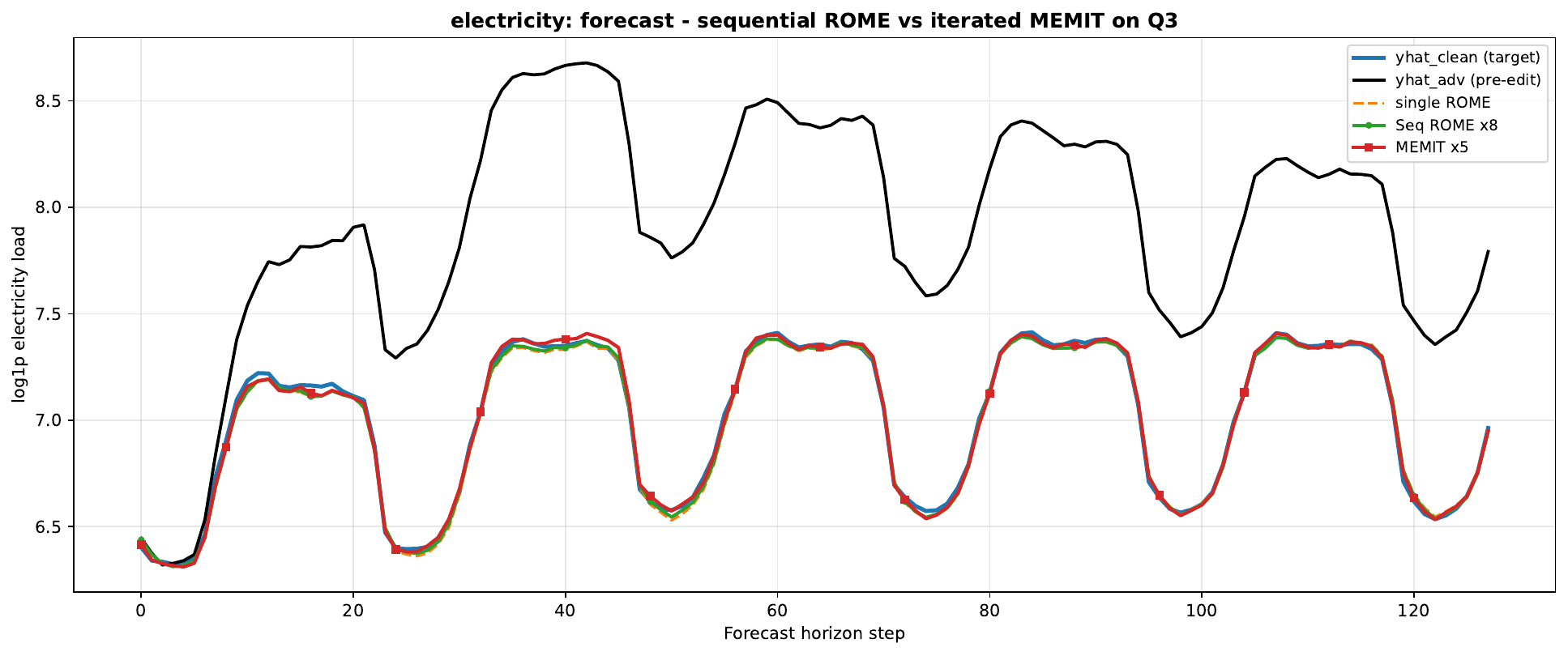}
  \caption{Forecast comparison under PGD
  at the primary absolute perturbation budget $\varepsilon=0.2$.
  The clean target and pre-edit adversarial forecast are shown alongside
  the forecasts after single ROME, sequential ROME, and
  iterated MEMIT.}
  \label{fig:forecast-overlay}
\end{figure}

\begin{figure}[H]
  \centering
  \includegraphics[width=0.9\linewidth]
  {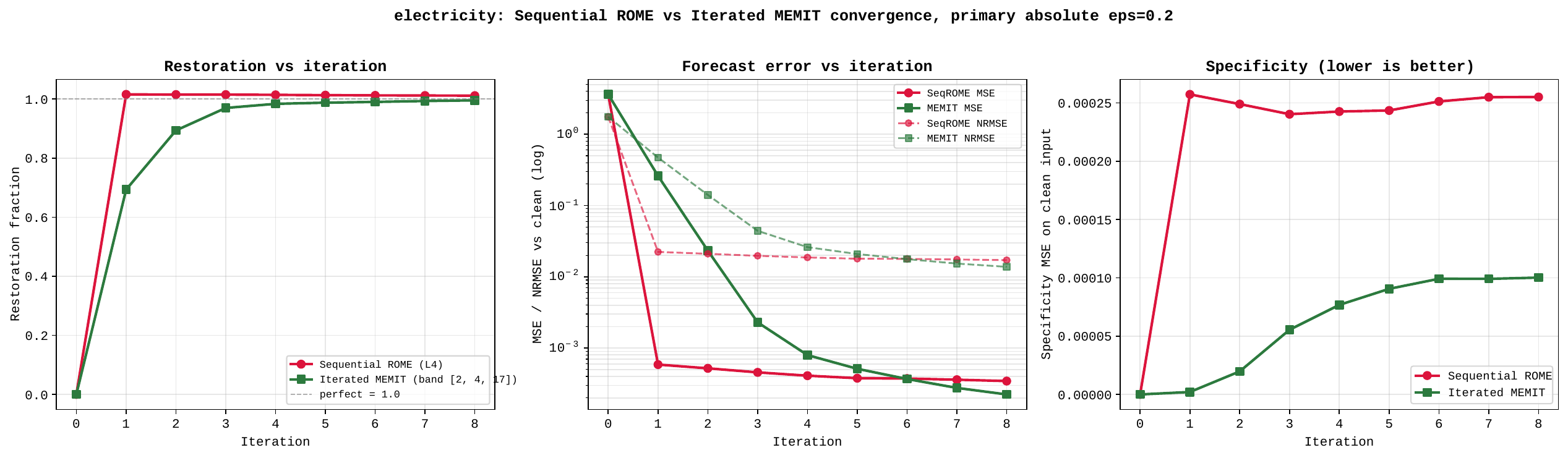}
  \caption{Sequential ROME vs.\ iterated MEMIT convergence on the focal
  Electricity example (\texttt{MT\_253}) under PGD at the primary absolute
  perturbation budget $\varepsilon=0.2$. From left to right: restoration
  fraction, forecast error against the clean prediction (log scale), and
  specificity error (clean-input MSE) across editing iterations. SeqROME
  reaches $R\!\approx\!1$ in a single iteration and holds a fixed specificity
  cost, whereas iterated MEMIT restores more
  slowly but crosses below SeqROME in forecast error around iteration~6 and
  keeps a lower specificity error. Both
  methods approach complete restoration.}
  \label{fig:seqmemit}
\end{figure}

Figure~\ref{fig:seqmemit} tracks Sequential ROME and iterated MEMIT across editing
iterations on the focal Electricity example, and Figure~\ref{fig:forecast-overlay}
overlays the resulting forecasts. Sequential ROME reaches near-complete restoration
in a single iteration and then holds a small, fixed specificity cost, whereas
iterated MEMIT restores more gradually but ultimately reaches a comparable or
slightly lower error while remaining at least as specific
(Table~\ref{tab:seed-sweep-all}). The balance between the two is dataset-specific:
SeqROME is the most consistent editor across attack families, while MEMIT attains the
lower error and specificity under PGD on Electricity and Traffic
(Figures~\ref{fig:seqmemit-etth1} and~\ref{fig:seqmemit-traffic}).

\begin{figure}[H]
  \centering

  \begin{minipage}[t]{1\linewidth}
    \centering
    \includegraphics[width=\linewidth]
    {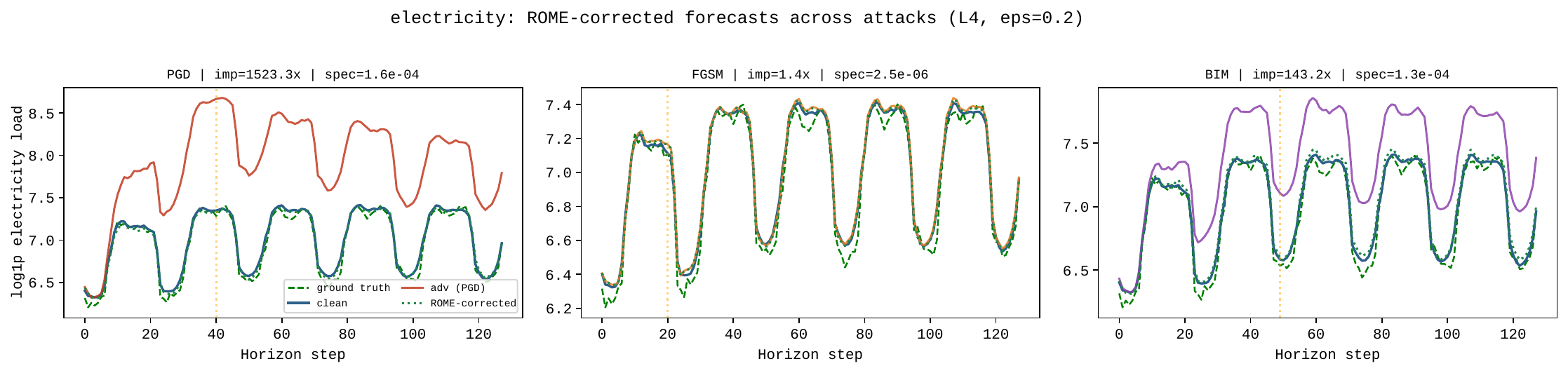}\\
    \small (a) ROME-corrected forecast across three attacks
  \end{minipage}

  \vspace{5mm}

  \begin{minipage}[t]{0.9\linewidth}
    \centering
    \includegraphics[width=\linewidth]
    {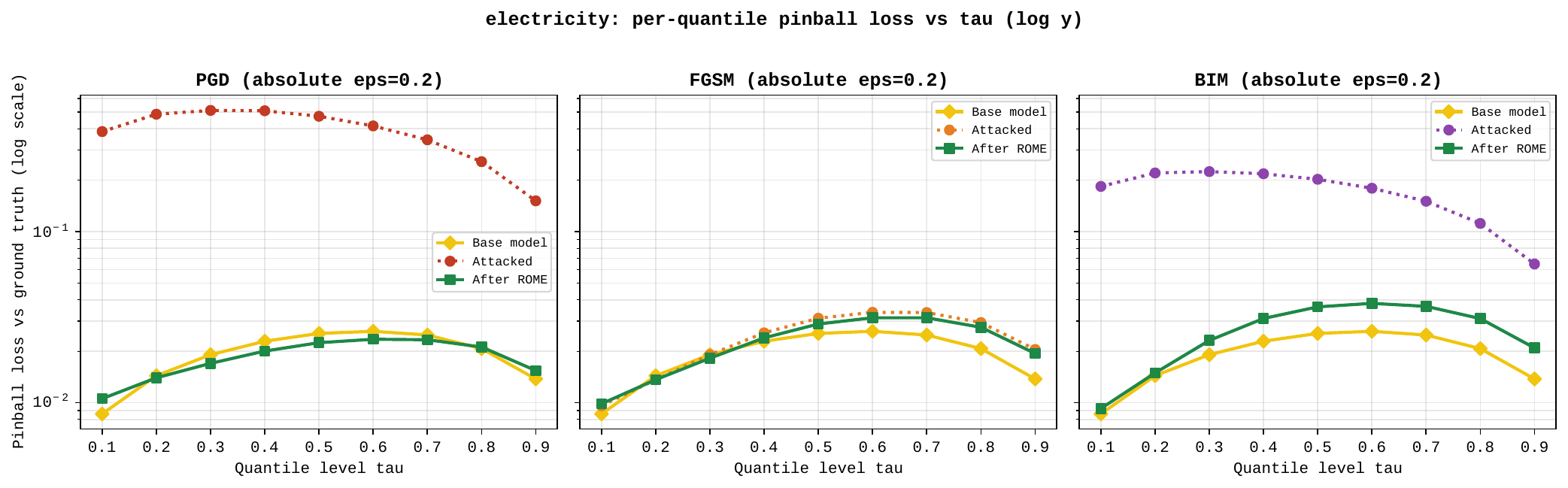}\\
    \small (b) Pinball loss across quantile levels $\tau$
  \end{minipage}

  \caption{ROME repair on \texttt{MT\_253} at the primary absolute
  perturbation budget $\varepsilon=0.2$.
  \textbf{(a)} Forecasts under PGD, FGSM, and BIM before and after a
  single ROME edit at the localized layer L4, compared with the clean
  forecast and held-out future.
  \textbf{(b)} Per-quantile pinball loss against the held-out future for
  the base model, attacked forecast, and ROME-corrected forecast across
  quantile levels $\tau=0.1$ to $0.9$ for the three attacks.}
  \label{fig:attack-rome}
\end{figure}

Figure~\ref{fig:attack-rome} shows that the single ROME edit generalizes across
attack families and quantile levels: the corrected forecast moves back toward the
clean forecast under PGD, FGSM, and BIM (panel a), and the pinball loss improves
across quantiles $\tau=0.1,\ldots,0.9$ (panel b), so the repair is not restricted to
one attack or one region of the predictive distribution.

\FloatBarrier

\subsection{Editors across datasets}
\label{app:rq2-datasets}
\begin{figure}[H]
  \centering
  \includegraphics[width=\linewidth]
  {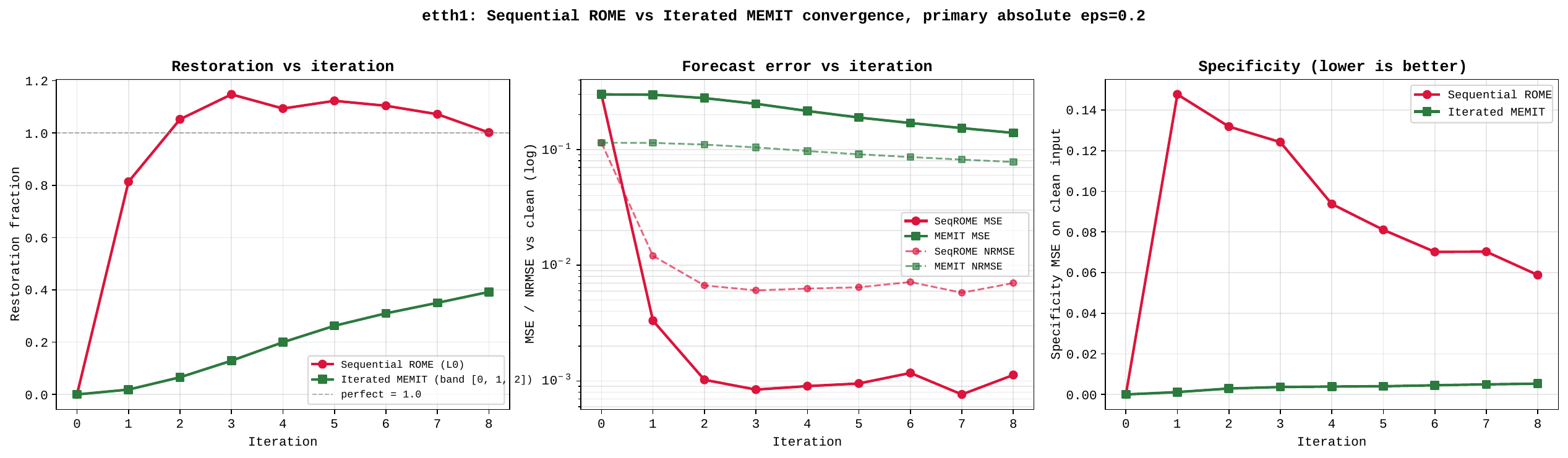}
  \caption{Sequential ROME vs.\ iterated MEMIT on ETTh1 (\texttt{OT}) under PGD at
  $\varepsilon=0.2$. Left to right: restoration fraction, forecast error vs.\ the
  clean forecast (log scale), and specificity error, all across editing iterations.
  SeqROME converges to $R\!\approx\!1$ with low, flat specificity, whereas iterated
  MEMIT plateaus at a much lower restoration and its specificity spikes by roughly an
  order of magnitude, mirroring the Electricity behavior in
  Figure~\ref{fig:seqmemit}.}
  \label{fig:seqmemit-etth1}
\end{figure}

\begin{figure}[H]
  \centering
  \includegraphics[width=\linewidth]
  {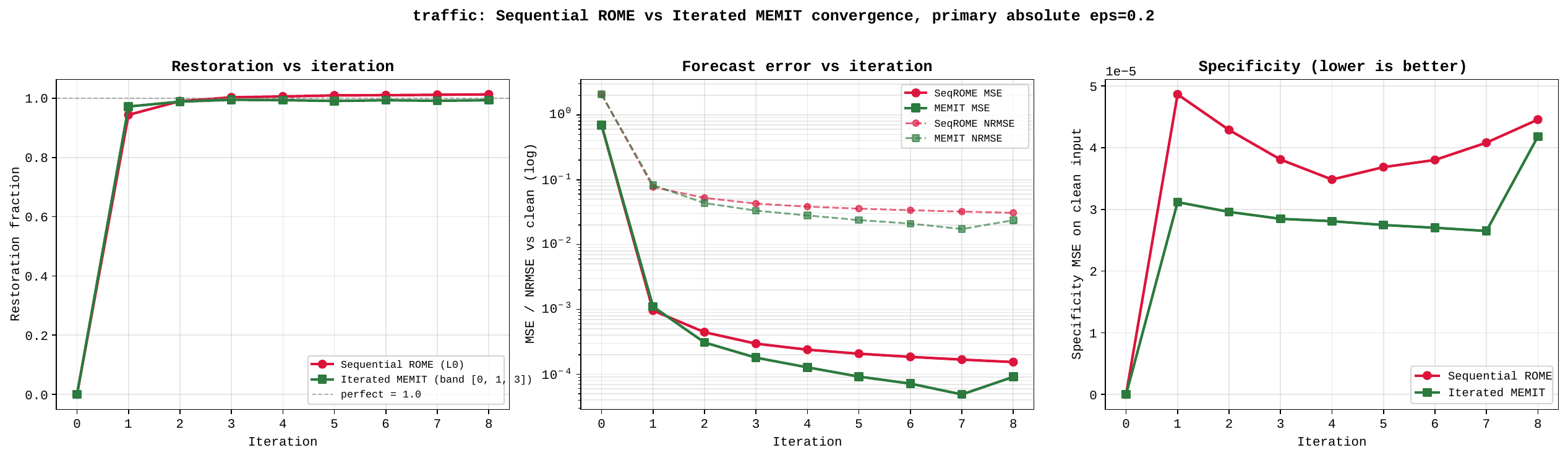}
  \caption{Sequential ROME vs.\ iterated MEMIT on Traffic (highest-variance sensor)
  under PGD at $\varepsilon=0.2$, in the same format as
  Figure~\ref{fig:seqmemit-etth1}. Both editors reach $R\!\approx\!1$ within a few
  iterations; iterated MEMIT attains the slightly lower final forecast error
  ($0.109$ vs.\ $0.111$) and the lower specificity error, with SeqROME close behind on both.}
  \label{fig:seqmemit-traffic}
\end{figure}

Figures~\ref{fig:seqmemit-etth1} and~\ref{fig:seqmemit-traffic} repeat the convergence
diagnostic on ETTh1 and Traffic, each reporting restoration, forecast error against
the clean prediction, and specificity across editing iterations. A single ROME edit
already removes the bulk of the corruption in one step, gaining most under the
stronger PGD and BIM attacks and little under the near-inert FGSM
(Table~\ref{tab:rq3-improvement}). Sequential ROME repeats the update at the same
layer, driving restoration to $R\!\approx\!1$ on every dataset, giving it the most
consistent restoration across datasets and attack families. The specificity
trade-off, however, is dataset-dependent: on ETTh1 the ROME-family editors incur a
high specificity cost ($\sim\!2.6\times10^{-2}$) while MEMIT stays more than an order
of magnitude lower, and on Electricity and Traffic MEMIT attains both the lower final
error and the lower specificity under PGD. Iterated MEMIT is thus strongest on
Electricity and Traffic, whereas on ETTh1 the band update only partially takes hold,
leaving a lower restoration that must be read together with its edit locality.

\vspace{2mm}

\section{Additional results for RQ3: generalization}
\label{app:rq3}

\subsection{Cross-dataset results}
\label{app:rq3-crossdata}

Table~\ref{tab:seed-sweep-all} gives the complete evaluation behind the focal
main-paper result, covering UCI Electricity, ETTh1,
and Traffic under PGD, FGSM, and BIM. Alongside NRMSE, MAE, WQL, and
$R_{\mathrm{edit}}$ it reports specificity, the clean-input drift each editor
introduces. PGD values are mean\,$\pm$\,standard deviation over 10 seeds; FGSM and BIM
are deterministic and reported as single values.

\FloatBarrier

Table~\ref{tab:rq3-improvement} recasts these errors as an NRMSE reduction factor
(NRMSE$_{\mathrm{adv}}/$NRMSE$_{\mathrm{edit}}$), normalizing for differing attack
severities. The factor is largest on Electricity and Traffic, which the attacks
damage most, and smallest on ETTh1; the iterative editors add the most on the
datasets where a single edit leaves the largest residual. No editor dominates
uniformly, and the ranking depends on both dataset and attack family.

\begin{table}[!ht]
\caption{Cross-dataset repair expressed as the NRMSE reduction factor
  NRMSE$_{\mathrm{adv}}/$NRMSE$_{\mathrm{edit}}$ at
  $\varepsilon=0.2$; larger factors indicate greater reduction of the
  attack-induced forecast error. PGD factors are computed from the
  10-seed mean NRMSE values in Table~\ref{tab:seed-sweep-all}; FGSM and
  BIM factors use their deterministic single-run values.}
  \centering
  \small
  \setlength{\tabcolsep}{6pt}
  \begin{tabular}{ll rrrr}
    \toprule
    Dataset & Attack & NRMSE$_{\text{adv}}$ & ROME & SeqROME & MEMIT \\
    \midrule

    \multirow{3}{*}{Electricity}
      & PGD  & $0.889$ & $38.5\times$ & $52.9\times$ & $61.3\times$ \\
      & FGSM & $0.019$ & $1.2\times$  & $1.4\times$  & $1.3\times$ \\
      & BIM  & $0.337$ & $12.2\times$ & $22.9\times$ & $19.4\times$ \\
    \midrule

    \multirow{3}{*}{ETTh1}
      & PGD  & $0.082$ & $2.7\times$ & $3.4\times$ & $1.3\times$ \\
      & FGSM & $0.070$ & $3.5\times$ & $2.9\times$ & $1.2\times$ \\
      & BIM  & $0.078$ & $2.9\times$ & $2.7\times$ & $1.2\times$ \\
    \midrule

    \multirow{3}{*}{Traffic}
      & PGD  & $0.835$ & $3.7\times$ & $7.5\times$ & $7.7\times$ \\
      & FGSM & $0.130$ & $1.1\times$ & $1.6\times$ & $1.8\times$ \\
      & BIM  & $0.292$ & $1.9\times$ & $5.3\times$ & $4.7\times$ \\
    \bottomrule
  \end{tabular}

  \label{tab:rq3-improvement}
\end{table}

\FloatBarrier

\begin{figure}[H]
  \centering
  \includegraphics[width=\linewidth]{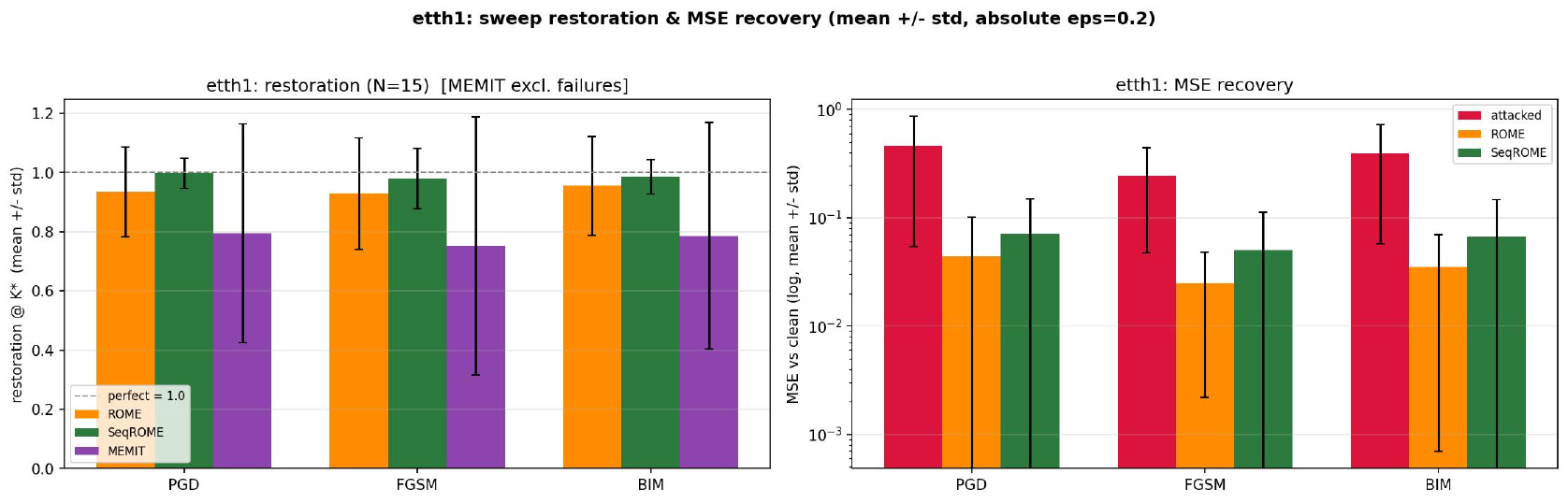}
  \caption{ETTh1 restoration and MSE recovery aggregated over the population sweep
  ($N{=}15$ windows, $\varepsilon=0.2$, MEMIT excluding flagged failures). Left:
  restoration fraction at $K^\star$ (mean $\pm$ std) for ROME, SeqROME, and MEMIT
  under PGD, FGSM, and BIM; the dashed line marks perfect restoration $R{=}1$. Right:
  MSE vs.\ the clean forecast (log scale) for the attacked, ROME, and SeqROME
  forecasts.}
  \label{fig:restoration-etth1}
\end{figure}

\begin{figure}[H]
  \centering
  \includegraphics[width=\linewidth]{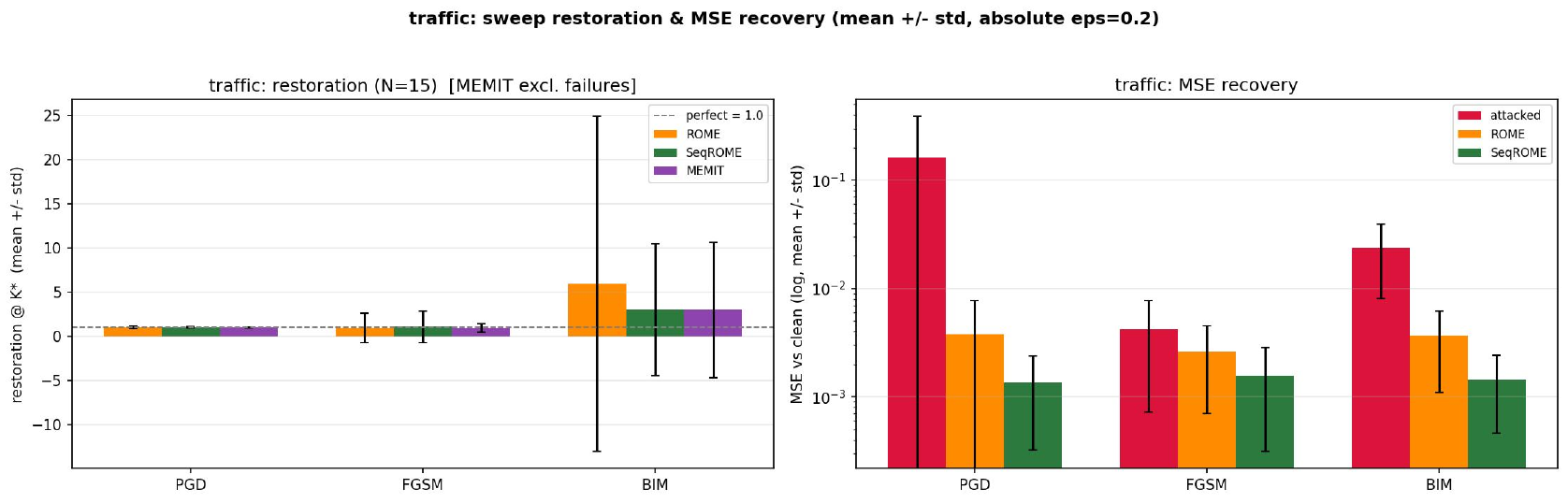}
  \caption{Traffic restoration and MSE recovery aggregated over the population sweep
  ($N{=}15$ windows, $\varepsilon=0.2$, MEMIT excluding flagged failures), in the same
  format as Figure~\ref{fig:restoration-etth1}. SeqROME restores most reliably; ROME
  and MEMIT show larger variance under BIM.}
  \label{fig:restoration-traffic}
\end{figure}

The restoration behavior also holds beyond the single focal window.
Figures~\ref{fig:restoration-etth1} and~\ref{fig:restoration-traffic} aggregate restoration
and MSE recovery over the population sweep ($N{=}15$ windows) on ETTh1 and Traffic:
SeqROME restores most reliably across all three attacks, ROME tracks it closely, and
MEMIT (failures excluded) shows the largest variance, consistent with the
per-dataset editor behavior in Section~\ref{app:rq2}.

\FloatBarrier

\subsection{Cross-channel results}
\label{app:channels}

Tables~\ref{tab:channels}, \ref{tab:channels-etth1}, and
\ref{tab:channels-traffic} report the per-channel single-shot ROME results
for Electricity, ETTh1, and Traffic, respectively. For each channel, the
editing layer $L^\star$ is identified through causal tracing and then reused
across PGD, FGSM, and BIM. NRMSE and MAE are measured against the clean
forecast, while WQL is measured against the held-out ground truth. These
results test whether the localize-and-repair behavior observed on the focal
series extends to other channels within each dataset.

\paragraph{Electricity.}
Table~\ref{tab:channels} reports the seven quality-filtered UCI Electricity clients.
The traced layer $L^\star$ varies widely across channels, yet a single ROME edit
lowers NRMSE, MAE, and WQL for every channel and attack, with the largest gains under
PGD and BIM and smaller ones under the near-inert FGSM.

\begin{table}[!ht]
  \caption{Per-channel single-shot ROME repair at $\varepsilon=0.2$ on the
  seven quality-filtered UCI Electricity clients. $L^\star$ is the
  causally-traced target layer (varies by channel); NRMSE and MAE are against
  the clean forecast, WQL against the held-out ground truth.}
  \centering
  \small
  \setlength{\tabcolsep}{4pt}
  \begin{tabular}{l r l rr rr rr}
    \toprule
    Channel & $L^\star$ & Attack &
      NRMSE$_{\text{adv}}$ & NRMSE$_{\text{rome}}$ &
      MAE$_{\text{adv}}$   & MAE$_{\text{rome}}$   &
      WQL$_{\text{adv}}$   & WQL$_{\text{rome}}$   \\
    \midrule
    \multirow{3}{*}{MT\_002} & \multirow{3}{*}{17}
      & PGD  & 3.12 & 0.372 & 1.88 & 0.190 & 0.777 & 0.064 \\
    & & FGSM & 0.17 & 0.094 & 0.09 & 0.045 & 0.047 & 0.039 \\
    & & BIM  & 0.68 & 0.202 & 0.37 & 0.120 & 0.162 & 0.056 \\
    \cmidrule(lr){1-9}
    \multirow{3}{*}{MT\_061} & \multirow{3}{*}{17}
      & PGD  & 1.21 & 0.129 & 1.04 & 0.115 & 0.431 & 0.065 \\
    & & FGSM & 0.10 & 0.065 & 0.09 & 0.057 & 0.075 & 0.063 \\
    & & BIM  & 0.15 & 0.088 & 0.14 & 0.080 & 0.089 & 0.068 \\
    \cmidrule(lr){1-9}
    \multirow{3}{*}{MT\_129} & \multirow{3}{*}{0}
      & PGD  & 3.15 & 0.356 & 1.04 & 0.120 & 0.468 & 0.078 \\
    & & FGSM & 0.39 & 0.264 & 0.13 & 0.086 & 0.074 & 0.061 \\
    & & BIM  & 1.05 & 0.445 & 0.37 & 0.153 & 0.188 & 0.091 \\
    \cmidrule(lr){1-9}
    \multirow{3}{*}{MT\_197} & \multirow{3}{*}{4}
      & PGD  & 2.10 & 0.077 & 1.53 & 0.053 & 0.628 & 0.039 \\
    & & FGSM & 0.18 & 0.141 & 0.14 & 0.108 & 0.074 & 0.063 \\
    & & BIM  & 0.33 & 0.161 & 0.27 & 0.130 & 0.127 & 0.068 \\
    \cmidrule(lr){1-9}
    \multirow{3}{*}{MT\_253} & \multirow{3}{*}{4}
      & PGD  & 0.87 & 0.022 & 0.90 & 0.020 & 0.393 & 0.019 \\
    & & FGSM & 0.02 & 0.016 & 0.02 & 0.014 & 0.024 & 0.023 \\
    & & BIM  & 0.35 & 0.029 & 0.36 & 0.028 & 0.173 & 0.027 \\
    \cmidrule(lr){1-9}
    \multirow{3}{*}{MT\_306} & \multirow{3}{*}{15}
      & PGD  & 1.08 & 0.041 & 0.64 & 0.030 & 0.272 & 0.033 \\
    & & FGSM & 0.06 & 0.039 & 0.04 & 0.027 & 0.039 & 0.035 \\
    & & BIM  & 0.27 & 0.037 & 0.20 & 0.028 & 0.104 & 0.034 \\
    \cmidrule(lr){1-9}
    \multirow{3}{*}{MT\_369} & \multirow{3}{*}{18}
      & PGD  & 4.23 & 0.289 & 1.81 & 0.125 & 0.859 & 0.090 \\
    & & FGSM & 0.28 & 0.221 & 0.11 & 0.087 & 0.075 & 0.067 \\
    & & BIM  & 1.78 & 0.274 & 0.75 & 0.118 & 0.358 & 0.089 \\
    \bottomrule
  \end{tabular}
  \label{tab:channels}
\end{table}

\paragraph{ETTh1.}
Table~\ref{tab:channels-etth1} extends this to the seven ETTh1 variables, whose
editing layers concentrate in the earliest blocks. ROME reduces the forecast error on
most variables; the smaller gain on MULL shows that a single rank-one edit helps most
when the attack-induced behavior is strongly localized for a series.

\begin{table}[tp]
  \caption{Per-channel single-shot ROME repair at $\varepsilon=0.2$ on
  the seven ETTh1 variables. $L^\star$ is the causally traced target layer,
  which varies by channel. NRMSE and MAE are measured against the clean
  forecast, while WQL is measured against the held-out ground truth.}
  \centering
  \small
  \setlength{\tabcolsep}{4pt}
  \begin{tabular}{ll r rr rr rr}
    \toprule
    Channel & Attack & $L^\star$ &
      NRMSE$_{\text{adv}}$ & NRMSE$_{\text{rome}}$ &
      MAE$_{\text{adv}}$   & MAE$_{\text{rome}}$   &
      WQL$_{\text{adv}}$   & WQL$_{\text{rome}}$   \\
    \midrule
    HUFL & PGD  & 0 & 0.20 & 0.067 & 1.16 & 0.395 & 1.131 & 0.915 \\
    HUFL & FGSM & 0 & 0.19 & 0.060 & 1.08 & 0.351 & 1.107 & 0.905 \\
    HUFL & BIM  & 0 & 0.20 & 0.066 & 1.15 & 0.387 & 1.129 & 0.913 \\
    \midrule
    HULL & PGD  & 0 & 0.21 & 0.048 & 0.37 & 0.078 & 0.323 & 0.295 \\
    HULL & FGSM & 0 & 0.11 & 0.049 & 0.18 & 0.085 & 0.313 & 0.299 \\
    HULL & BIM  & 0 & 0.16 & 0.048 & 0.28 & 0.079 & 0.320 & 0.298 \\
    \midrule
    MUFL & PGD  & 0 & 0.09 & 0.038 & 0.51 & 0.208 & 0.992 & 0.882 \\
    MUFL & FGSM & 0 & 0.09 & 0.038 & 0.48 & 0.206 & 0.983 & 0.883 \\
    MUFL & BIM  & 0 & 0.09 & 0.038 & 0.50 & 0.209 & 0.990 & 0.883 \\
    \midrule
    MULL & PGD  & 0 & 0.11 & 0.076 & 0.18 & 0.130 & 0.326 & 0.306 \\
    MULL & FGSM & 0 & 0.11 & 0.073 & 0.16 & 0.119 & 0.323 & 0.309 \\
    MULL & BIM  & 0 & 0.11 & 0.075 & 0.17 & 0.125 & 0.325 & 0.307 \\
    \midrule
    LUFL & PGD  & 1 & 0.18 & 0.086 & 0.46 & 0.179 & 0.390 & 0.262 \\
    LUFL & FGSM & 1 & 0.10 & 0.055 & 0.23 & 0.123 & 0.326 & 0.270 \\
    LUFL & BIM  & 1 & 0.18 & 0.101 & 0.44 & 0.220 & 0.386 & 0.288 \\
    \midrule
    LULL & PGD  & 0 & 3.15 & 0.328 & 0.98 & 0.099 & 0.407 & 0.080 \\
    LULL & FGSM & 0 & 0.49 & 0.286 & 0.15 & 0.081 & 0.093 & 0.078 \\
    LULL & BIM  & 0 & 1.01 & 0.260 & 0.33 & 0.074 & 0.145 & 0.075 \\
    \midrule
    OT & PGD  & 0 & 0.08 & 0.030 & 0.39 & 0.137 & 0.511 & 0.465 \\
    OT & FGSM & 0 & 0.07 & 0.020 & 0.33 & 0.083 & 0.504 & 0.461 \\
    OT & BIM  & 0 & 0.08 & 0.027 & 0.37 & 0.122 & 0.508 & 0.463 \\
    \bottomrule
  \end{tabular}

  \label{tab:channels-etth1}
\end{table}

\paragraph{Traffic.}
Table~\ref{tab:channels-traffic} reports seven representative Traffic sensors, most
localizing to layer~0. ROME again gives large reductions under PGD and BIM; sensor~840
is the hardest case, improved under all three attacks but with the highest residual
error.

\begin{table}[h]
  \caption{Per-channel single-shot ROME repair at $\varepsilon=0.2$ on
  seven representative Traffic sensors. $L^\star$ is the causally traced
  target layer, which varies by sensor. NRMSE and MAE are measured against
  the clean forecast, while WQL is measured against the held-out ground truth.}
  \centering
  \small
  \setlength{\tabcolsep}{4pt}
  \begin{tabular}{ll r rr rr rr}
    \toprule
    Channel & Attack & $L^\star$ &
      NRMSE$_{\text{adv}}$ & NRMSE$_{\text{rome}}$ &
      MAE$_{\text{adv}}$   & MAE$_{\text{rome}}$   &
      WQL$_{\text{adv}}$   & WQL$_{\text{rome}}$   \\
    \midrule
    sensor\_406 & PGD  & 0 & 0.335 & 0.064 & 0.103 & 0.018 & 0.044 & 0.020 \\
    sensor\_406 & FGSM & 0 & 0.130 & 0.113 & 0.035 & 0.030 & 0.025 & 0.024 \\
    sensor\_406 & BIM  & 0 & 0.292 & 0.158 & 0.093 & 0.044 & 0.037 & 0.023 \\
    \midrule
    sensor\_617 & PGD  & 1 & 0.562 & 0.059 & 0.245 & 0.018 & 0.099 & 0.012 \\
    sensor\_617 & FGSM & 1 & 0.042 & 0.039 & 0.011 & 0.010 & 0.010 & 0.009 \\
    sensor\_617 & BIM  & 1 & 0.109 & 0.025 & 0.021 & 0.006 & 0.014 & 0.009 \\
    \midrule
    sensor\_701 & PGD  & 0 & 0.184 & 0.092 & 0.070 & 0.023 & 0.037 & 0.019 \\
    sensor\_701 & FGSM & 0 & 0.106 & 0.067 & 0.031 & 0.022 & 0.023 & 0.020 \\
    sensor\_701 & BIM  & 0 & 0.175 & 0.085 & 0.064 & 0.025 & 0.032 & 0.019 \\
    \midrule
    sensor\_632 & PGD  & 0 & 0.758 & 0.173 & 0.308 & 0.057 & 0.125 & 0.026 \\
    sensor\_632 & FGSM & 0 & 0.042 & 0.038 & 0.012 & 0.011 & 0.012 & 0.011 \\
    sensor\_632 & BIM  & 0 & 0.229 & 0.033 & 0.069 & 0.009 & 0.033 & 0.011 \\
    \midrule
    sensor\_413 & PGD  & 0 & 0.426 & 0.022 & 0.198 & 0.007 & 0.077 & 0.006 \\
    sensor\_413 & FGSM & 0 & 0.014 & 0.014 & 0.005 & 0.005 & 0.006 & 0.006 \\
    sensor\_413 & BIM  & 0 & 0.021 & 0.020 & 0.006 & 0.006 & 0.006 & 0.006 \\
    \midrule
    sensor\_840 & PGD  & 14 & 5.537 & 0.179 & 0.165 & 0.005 & 0.071 & 0.007 \\
    sensor\_840 & FGSM & 14 & 0.048 & 0.048 & 0.001 & 0.001 & 0.005 & 0.005 \\
    sensor\_840 & BIM  & 14 & 1.436 & 0.497 & 0.032 & 0.011 & 0.016 & 0.008 \\
    \midrule
    sensor\_470 & PGD  & 0 & 0.548 & 0.022 & 0.207 & 0.006 & 0.086 & 0.006 \\
    sensor\_470 & FGSM & 0 & 0.038 & 0.018 & 0.008 & 0.005 & 0.005 & 0.004 \\
    sensor\_470 & BIM  & 0 & 0.114 & 0.012 & 0.022 & 0.004 & 0.012 & 0.004 \\
    \bottomrule
  \end{tabular}

  \label{tab:channels-traffic}
\end{table}

Across datasets the editing layer varies both between and within datasets, yet the
repair pattern is consistent: single-shot ROME helps most when the attack shifts the
forecast substantially (PGD, BIM) and least for near-inert FGSM. The site must be
localized per series, but the resulting rank-one repair generalizes across channels,
datasets, and attacks.

\subsection{Cross-attack results}
\label{app:rq3-crossattack}
Across all three datasets the pre-repair severity ordering at $\varepsilon=0.2$ is
PGD $>$ BIM $>$ FGSM (Attacked rows of Table~\ref{tab:seed-sweep-all}). The editing
site is localized once from PGD and then held fixed for FGSM and BIM, with the edit
recomputed per attack, testing whether a PGD-localized site transfers across attack
families. Relative recovery tracks the initial severity: a single edit gains most on
the strong PGD and BIM attacks and little on near-inert FGSM, where the attacked
forecast is already close to clean (e.g.\ Traffic FGSM), and iterative editing closes
more of the residual gap under the strongest attacks
(Table~\ref{tab:rq3-improvement}).

\subsection{Attack-strength analysis}
\label{app:rq3-strength}
\label{app:eps-sweep}
Tables~\ref{tab:eps-sweep}--\ref{tab:eps-traffic} sweep the attack budget
$\varepsilon\in\{0.1,0.2,0.3,0.4\}$ with a single-seed ROME edit located at the
primary budget. Pre-repair error grows steadily with $\varepsilon$ while post-repair
error stays low across the range, so the edit located at one budget continues to work
as the attack strengthens. FGSM's scalar-slope restoration $R_{K^\star}$ is unstable
at the weakest attacks because its baseline forecast shift is near zero, which
ill-conditions the normalized ratio even when the MSE is already tiny.


\begin{table}[t]
  \caption{$\varepsilon$ sweep on \texttt{MT\_253} (Electricity).
  MSE and WQL are measured against the clean forecast;
  $R_{K^\star}$ is the scalar-slope restoration at the maximum-deviation
  forecast step. FGSM's $R_{K^\star}$ is unstable because its baseline
  forecast shift is near zero.}
  \centering
  \small
  \begin{tabular}{llrrrr}
    \toprule
    Attack & $\varepsilon$ &
      MSE$_{\text{adv}}$ & MSE$_{\text{rome}}$ &
      WQL$_{\text{rome}}$ & $R_{K^\star}$ \\
    \midrule
    \multirow{4}{*}{PGD}
     & $0.10$ & $0.1237$ & $0.0003$ & $0.0121$ & $+1.00$ \\
     & $0.20$ & $0.9071$ & $0.0006$ & $0.0125$ & $+1.02$ \\
     & $0.30$ & $2.5542$ & $0.0009$ & $0.0148$ & $+1.02$ \\
     & $0.40$ & $6.0584$ & $0.0004$ & $0.0118$ & $+1.00$ \\
    \midrule
    \multirow{4}{*}{FGSM}
     & $0.10$ & $0.0009$ & $0.0004$ & $0.0131$ & $+0.51$ \\
     & $0.20$ & $0.0004$ & $0.0003$ & $0.0137$ & $+0.08$ \\
     & $0.30$ & $0.0004$ & $0.0003$ & $0.0136$ & $+0.16$ \\
     & $0.40$ & $0.0006$ & $0.0004$ & $0.0139$ & $+0.36$ \\
    \midrule
    \multirow{4}{*}{BIM}
     & $0.10$ & $0.0379$ & $0.0002$ & $0.0107$ & $+0.98$ \\
     & $0.20$ & $0.1470$ & $0.0010$ & $0.0152$ & $+0.96$ \\
     & $0.30$ & $0.3296$ & $0.0003$ & $0.0131$ & $+1.00$ \\
     & $0.40$ & $0.8223$ & $0.0008$ & $0.0174$ & $+1.02$ \\
    \bottomrule
  \end{tabular}

  \label{tab:eps-sweep}
\end{table}

\begin{table}[!t]
  \centering
  \small

  \caption{Attack-budget sweep on ETTh1 (\texttt{OT}), single-seed ROME repair,
  extending the Electricity sweep in Table~\ref{tab:eps-sweep} to
  $\varepsilon\in\{0.1,0.2,0.3,0.4\}$. All MSE/WQL values are against the clean
  forecast; $R_{K^\star}$ is scalar-slope restoration at the max-deviation step.}
  \label{tab:eps-etth1}

  \begin{tabular}{llrrrr}
    \toprule
    Attack & $\varepsilon$ &
      MSE$_{\text{adv}}$ & MSE$_{\text{rome}}$ &
      WQL$_{\text{rome}}$ & $R_{K^\star}$ \\
    \midrule
    \multirow{4}{*}{PGD}
     & $0.10$ & $0.036$ & $0.004$ & $0.334$ & $+1.02$ \\
     & $0.20$ & $0.156$ & $0.020$ & $0.333$ & $+0.81$ \\
     & $0.30$ & $0.367$ & $0.028$ & $0.330$ & $+1.08$ \\
     & $0.40$ & $0.683$ & $0.056$ & $0.337$ & $+1.14$ \\
    \midrule
    \multirow{4}{*}{FGSM}
     & $0.10$ & $0.033$ & $0.004$ & $0.335$ & $+1.11$ \\
     & $0.20$ & $0.112$ & $0.009$ & $0.331$ & $+0.97$ \\
     & $0.30$ & $0.221$ & $0.023$ & $0.329$ & $+0.83$ \\
     & $0.40$ & $0.347$ & $0.032$ & $0.334$ & $+1.00$ \\
    \midrule
    \multirow{4}{*}{BIM}
     & $0.10$ & $0.035$ & $0.004$ & $0.335$ & $+1.01$ \\
     & $0.20$ & $0.141$ & $0.017$ & $0.331$ & $+0.80$ \\
     & $0.30$ & $0.334$ & $0.028$ & $0.330$ & $+0.97$ \\
     & $0.40$ & $0.616$ & $0.041$ & $0.335$ & $+1.20$ \\
    \bottomrule
  \end{tabular}

  \vspace{10pt}

  \caption{Attack-budget sweep on Traffic (highest-variance sensor), single-seed
  ROME repair, extending the Electricity sweep in Table~\ref{tab:eps-sweep} to
  $\varepsilon\in\{0.1,0.2,0.3,0.4\}$. All MSE/WQL values are against the clean
  forecast; $R_{K^\star}$ is scalar-slope restoration at the max-deviation step.
  FGSM's $R_{K^\star}$ is ill-conditioned because its baseline forecast shift is
  near zero.}
  \label{tab:eps-traffic}

  \begin{tabular}{llrrrr}
    \toprule
    Attack & $\varepsilon$ &
      MSE$_{\text{adv}}$ & MSE$_{\text{rome}}$ &
      WQL$_{\text{rome}}$ & $R_{K^\star}$ \\
    \midrule
    \multirow{4}{*}{PGD}
     & $0.10$ & $0.016$ & $0.000$ & $0.012$ & $+0.99$ \\
     & $0.20$ & $0.017$ & $0.001$ & $0.014$ & $+0.94$ \\
     & $0.30$ & $0.022$ & $0.006$ & $0.022$ & $+0.89$ \\
     & $0.40$ & $0.020$ & $0.008$ & $0.024$ & $+1.04$ \\
    \midrule
    \multirow{4}{*}{FGSM}
     & $0.10$ & $0.001$ & $0.001$ & $0.012$ & $+0.60$ \\
     & $0.20$ & $0.003$ & $0.002$ & $0.018$ & $+0.32$ \\
     & $0.30$ & $0.004$ & $0.003$ & $0.023$ & $+0.20$ \\
     & $0.40$ & $0.004$ & $0.003$ & $0.028$ & $+0.19$ \\
    \midrule
    \multirow{4}{*}{BIM}
     & $0.10$ & $0.011$ & $0.001$ & $0.012$ & $+0.90$ \\
     & $0.20$ & $0.013$ & $0.004$ & $0.016$ & $+0.29$ \\
     & $0.30$ & $0.017$ & $0.001$ & $0.014$ & $+0.94$ \\
     & $0.40$ & $0.016$ & $0.001$ & $0.016$ & $+0.64$ \\
    \bottomrule
  \end{tabular}

\end{table}

\FloatBarrier

\subsubsection{Attack-strength radar view}
\label{app:eps-radar}
\begin{figure}[H]
  \centering
  \begin{minipage}[t]{0.48\linewidth}
    \centering
    \includegraphics[width=\linewidth]
    {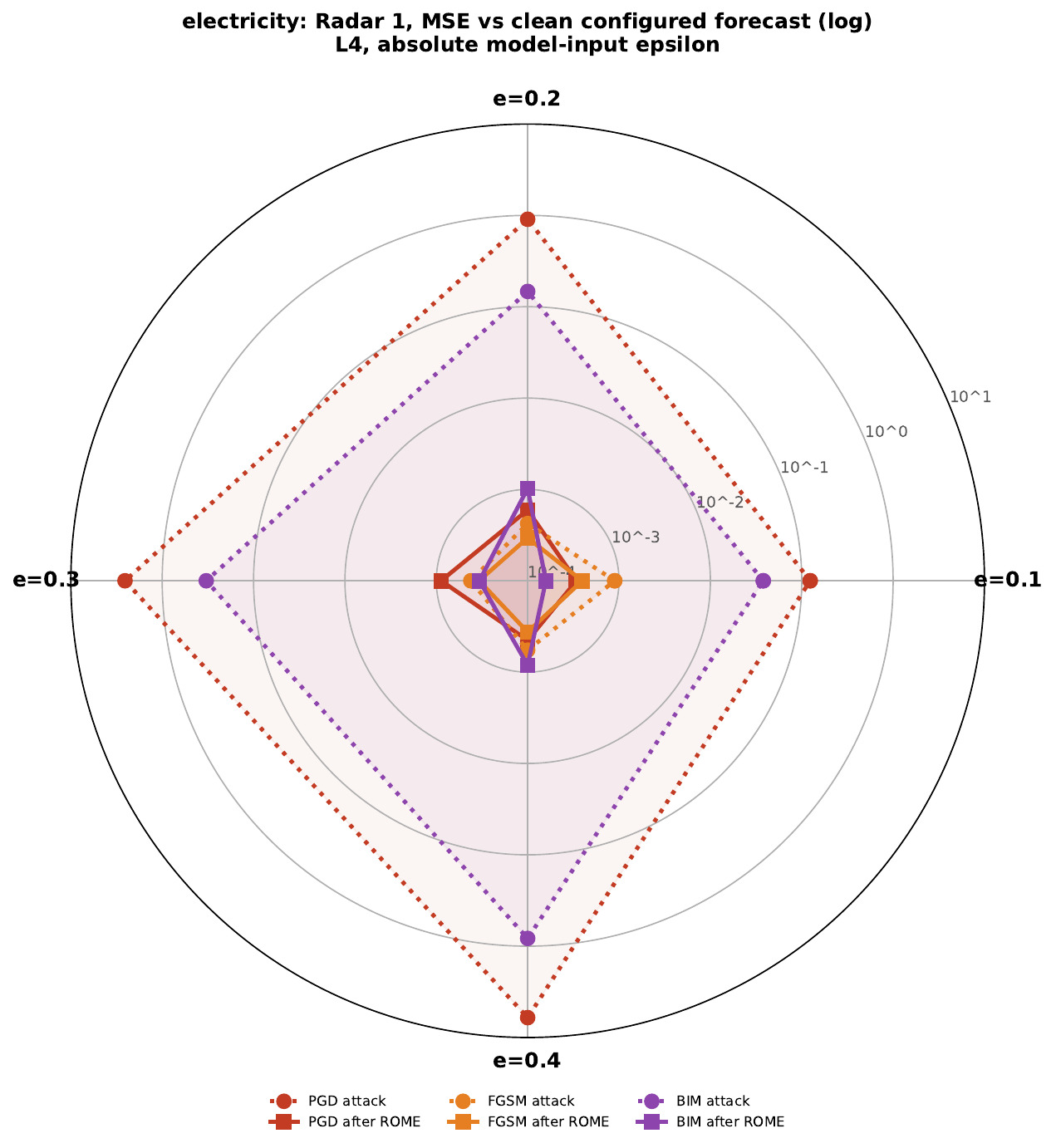}\\
    \small (a) Radar~1: MSE vs.\ clean forecast
  \end{minipage}\hfill
  \begin{minipage}[t]{0.48\linewidth}
    \centering
    \includegraphics[width=\linewidth]
    {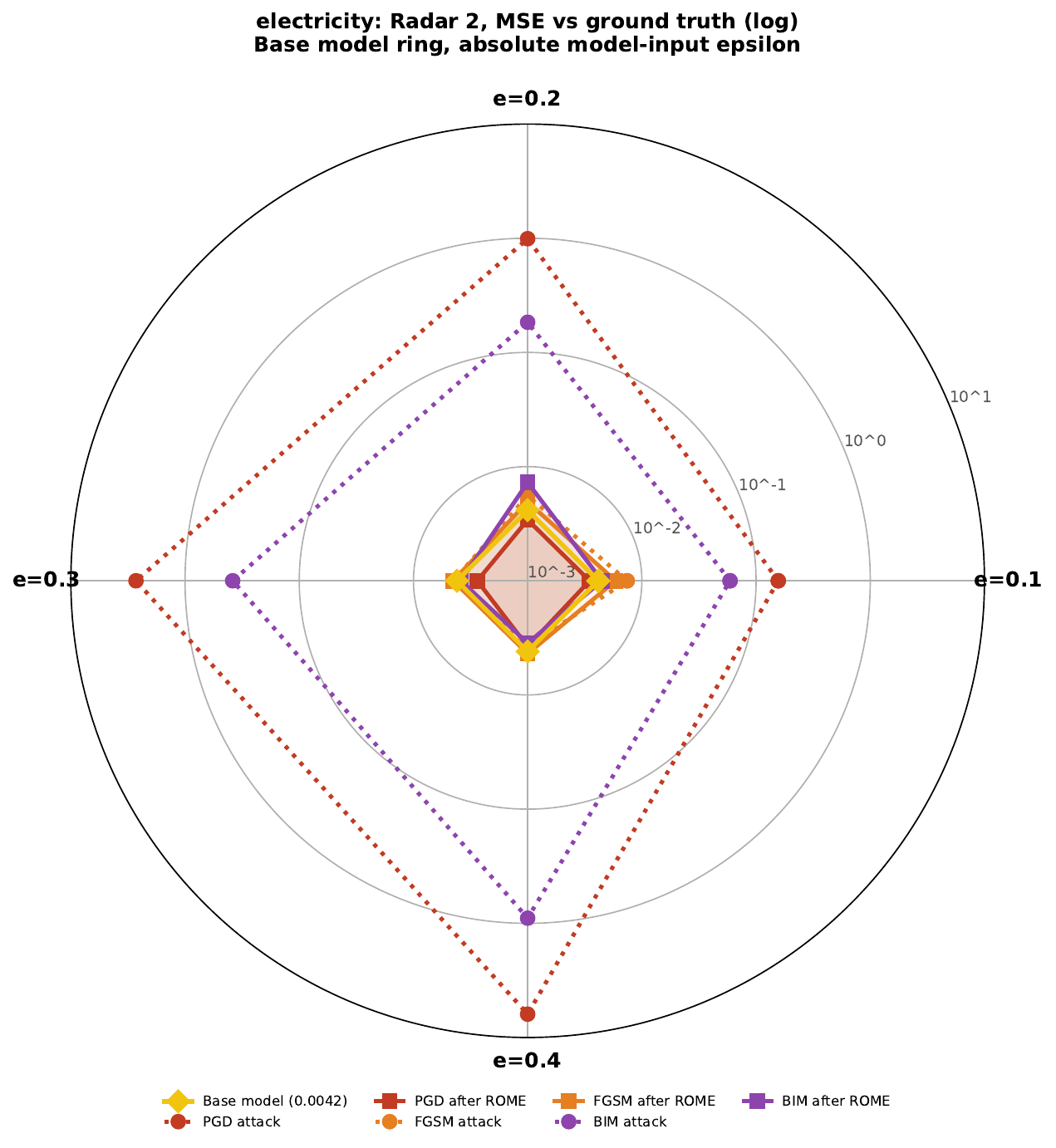}\\
    \small (b) Radar~2: MSE vs.\ ground truth
  \end{minipage}
  \caption{Attack-strength radar for the focal Electricity channel
  \texttt{MT\_253} (editing layer L4). Angular axes are the four budgets
  $\varepsilon\in\{0.1,0.2,0.3,0.4\}$; radius is MSE on a log scale (closer to
  the center is better). Dotted/circle polygons are attacked forecasts,
  solid/square polygons are post-ROME forecasts, colored by attack.
  \textbf{(a)} vs.\ the clean forecast: ROME shrinks every polygon inward, more
  so as $\varepsilon$ grows. \textbf{(b)} vs.\ ground truth, with the yellow
  base-model ring ($\mathrm{MSE}=0.0042$) as the accuracy floor; the post-ROME
  polygons fall back onto this ring.}
  \label{fig:radar-electricity}
\end{figure}

\begin{figure}[H]
  \centering
  \begin{minipage}[t]{0.48\linewidth}
    \centering
    \includegraphics[width=\linewidth]
    {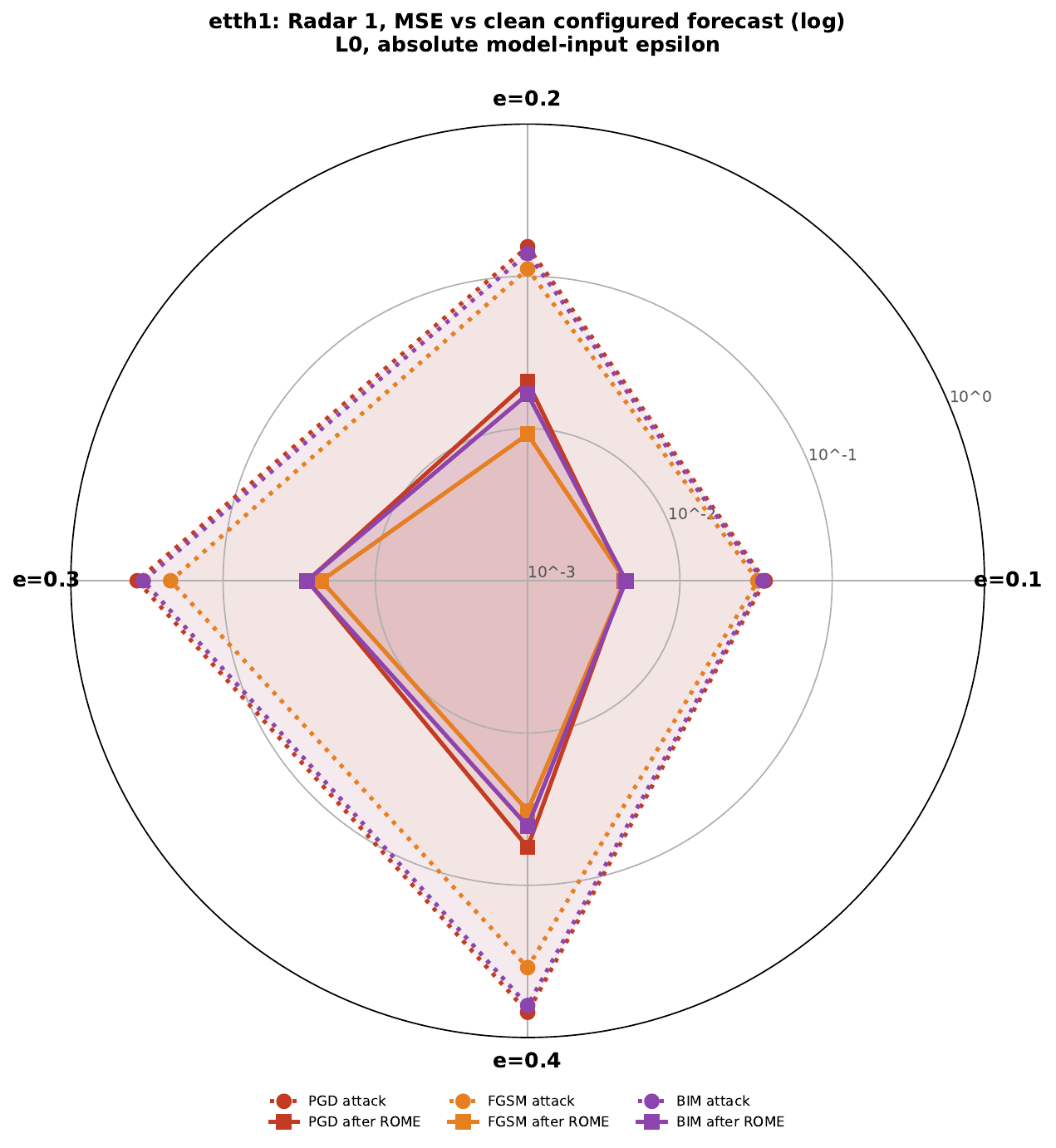}\\
    \small (a) Radar~1: MSE vs.\ clean forecast
  \end{minipage}\hfill
  \begin{minipage}[t]{0.48\linewidth}
    \centering
    \includegraphics[width=\linewidth]
    {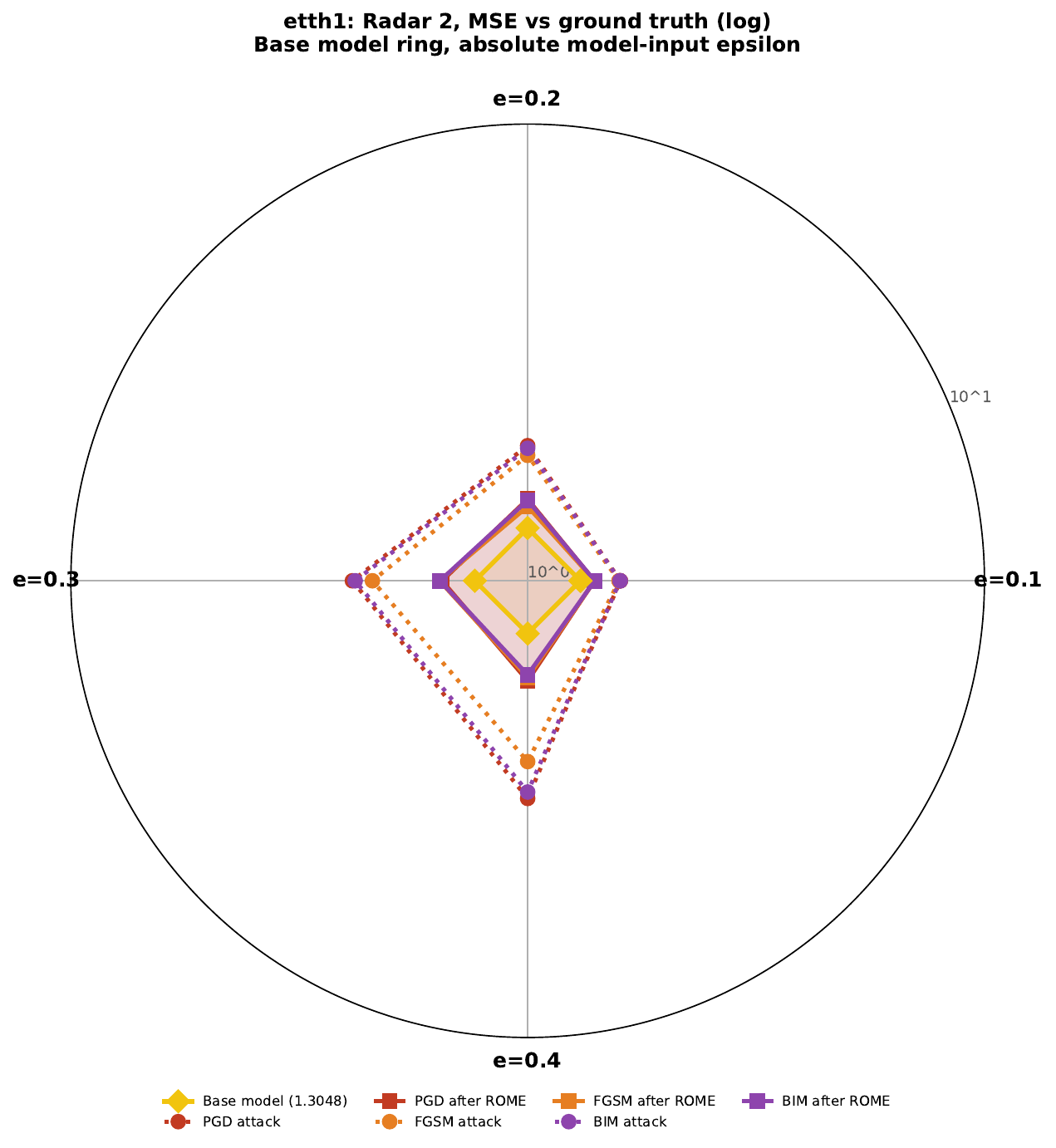}\\
    \small (b) Radar~2: MSE vs.\ ground truth
  \end{minipage}
  \caption{Attack-strength radar for ETTh1 (\texttt{OT}, editing layer L0), in
  the same format as Figure~\ref{fig:radar-electricity}. The base-model ring in
  \textbf{(b)} sits at $\mathrm{MSE}=1.3048$. ROME reduces the vs.-clean error
  at every budget in \textbf{(a)}; the FGSM spokes show the smallest gap because
  the attack is near-inert on ETTh1.}
  \label{fig:radar-etth1}
\end{figure}

\begin{figure}[H]
  \centering
  \begin{minipage}[t]{0.48\linewidth}
    \centering
    \includegraphics[width=\linewidth]
    {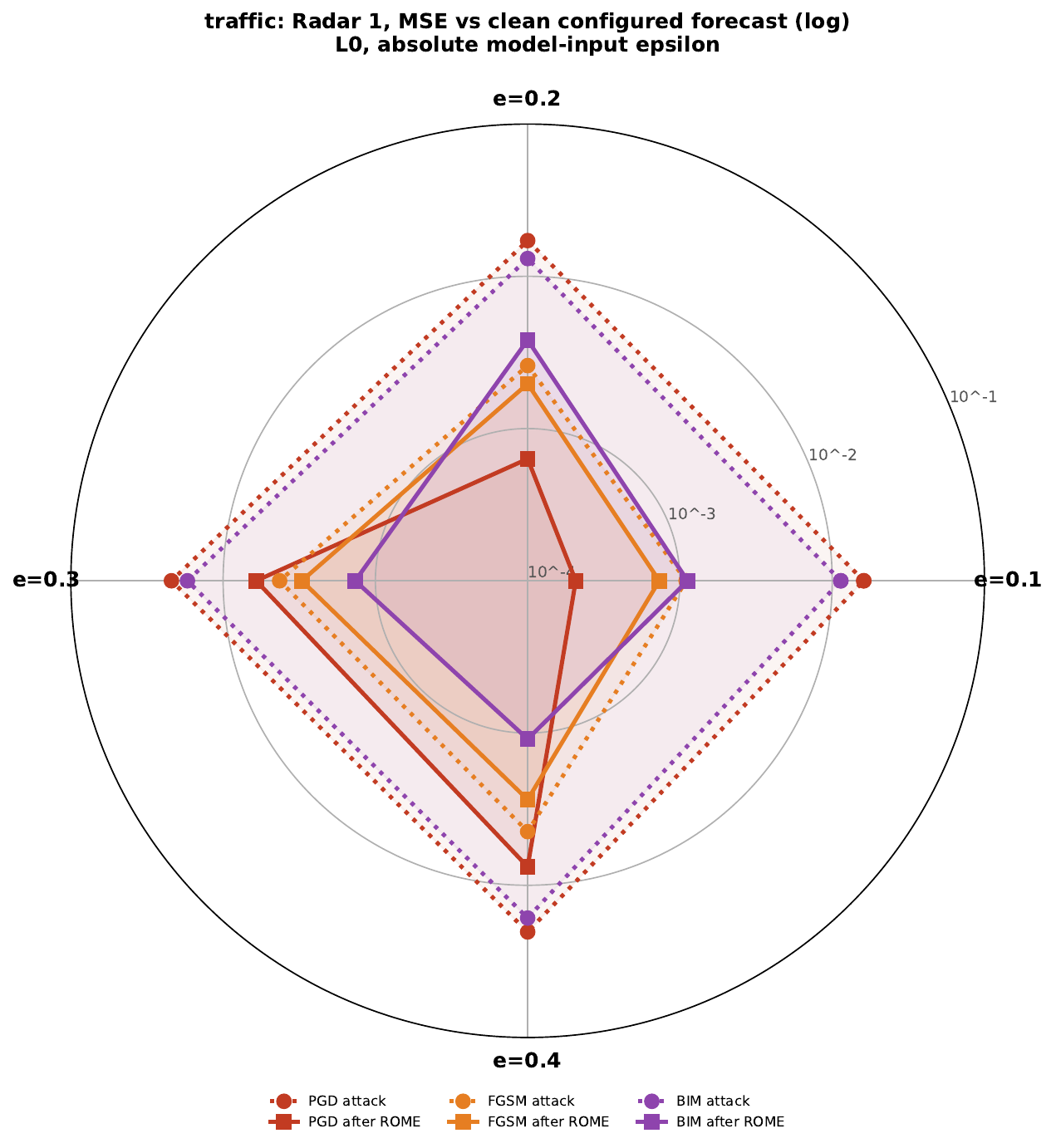}\\
    \small (a) Radar~1: MSE vs.\ clean forecast
  \end{minipage}\hfill
  \begin{minipage}[t]{0.48\linewidth}
    \centering
    \includegraphics[width=\linewidth]
    {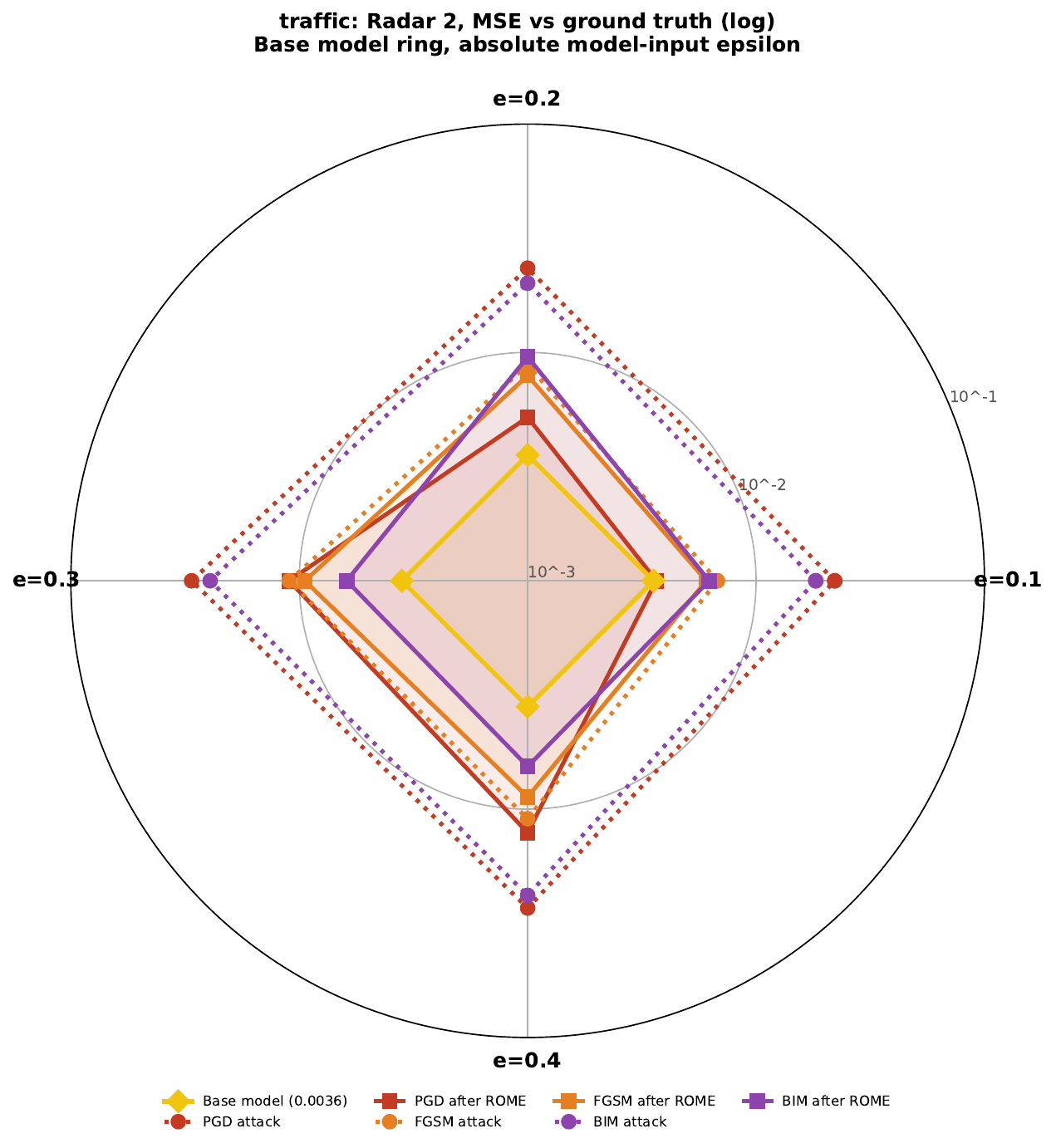}\\
    \small (b) Radar~2: MSE vs.\ ground truth
  \end{minipage}
  \caption{Attack-strength radar for the highest-variance Traffic sensor
  (editing layer L0), in the same format as
  Figure~\ref{fig:radar-electricity}. The base-model ring in \textbf{(b)} sits
  at $\mathrm{MSE}=0.0036$. As in the tables, PGD and BIM are repaired most,
  while the near-inert FGSM spokes leave the smallest gap between the attacked
  and post-ROME polygons.}
  \label{fig:radar-traffic}
\end{figure}

Figures~\ref{fig:radar-electricity}--\ref{fig:radar-traffic} present the
$\varepsilon$ sweeps of Tables~\ref{tab:eps-sweep}--\ref{tab:eps-traffic} as
paired radar charts. In each panel the four axes are the budgets
$\varepsilon\in\{0.1,0.2,0.3,0.4\}$ and the radius is MSE on a log scale, so a
polygon nearer the center is a lower error; dotted polygons are the attacked
forecasts and solid polygons the same forecasts after a single ROME edit, one
color per attack. Radar~1 (left) measures error against the clean forecast: the
solid polygon lies inside the dotted one at every budget, and the gap grows with
$\varepsilon$. Radar~2 (right) measures error against the ground truth and adds
the base-model ring, the clean model's error floor; after editing the polygons
fall back onto this ring, so the repair restores near-clean accuracy rather than
only reducing the relative shift. The exceptions are the FGSM spokes on ETTh1 and
Traffic, the near-inert cases of Tables~\ref{tab:eps-etth1}
and~\ref{tab:eps-traffic}, where the attack barely leaves the ring.

\FloatBarrier
\clearpage

\clearpage

\clearpage

\newpage

\end{document}